\documentclass[11pt]{article}

\usepackage[preprint]{acl}

\usepackage{times}
\usepackage{latexsym}
\usepackage{hyperref}
\usepackage{amsmath}
\usepackage{amssymb}
\usepackage{booktabs}

\usepackage[T1]{fontenc}

\usepackage[utf8]{inputenc}

\usepackage{fvextra}

\fvset{breaklines=true}

\usepackage{microtype}

\usepackage{inconsolata}

\usepackage{graphicx}

\usepackage{listings}
\usepackage{subcaption}
\usepackage{verbatim}
\usepackage[utf8]{inputenc}
\usepackage{enumitem}
\usepackage{booktabs}
\usepackage{multicol}
\usepackage{multirow}
\usepackage{todonotes}
\usepackage{bbm}

\lstdefinestyle{smalllisting}{
    basicstyle=\small\ttfamily
}

\usepackage{xcolor} 
\definecolor{lightblue}{rgb}{.50,.90,0.51}
\definecolor{tri}{rgb}{.25,.88,.82}
\definecolor{lilac}{rgb}{0.85,0.64,0.85}
\definecolor{atomictangerine}{rgb}{1.0, 0.6, 0.4}
\definecolor{dkgreen}{rgb}{0,0.45,0}

\lstdefinestyle{pythonstyle}{
  frame=tb,
  language=python,
  aboveskip=3mm,
  belowskip=3mm,
  showstringspaces=false,
  columns=flexible,
  basicstyle={\small\ttfamily},
  numbers=none,
  numberstyle=\tiny\color{gray},
  keywordstyle=\color{dkgreen},
  commentstyle=\color{dkgreen},
  breaklines=true,
  breakatwhitespace=true,
  tabsize=3,
  escapeinside={`}{`},
  breakindent=0pt,
  otherkeywords={these}
}

\title{Same Checkpoints, Opposite Conclusions: How Evaluation Choices Shape Measured Evidence Use Across Post-Training}

\author{
Md Arid Hasan$^1$, Sayeed Shafayet Chowdhury$^2$, Syed Ishtiaque Ahmed$^1$\\
$^1$University of Toronto, $^2$Indiana University Indianapolis \\  
{\tt \{arid, ishtiaque\}@cs.toronto.edu}\\
}

\begin{document}
\maketitle

\begin{abstract}
Does post-training make language models more likely to repeat a false answer from a passage? We tested OLMo~2 7B on 4,798 PopQA items under two prompt formats and two generation limits. With plain text, the share of responses naming only the false candidate rose by 6.04 percentage points from direct preference optimization to reinforcement learning with verifiable rewards at 32 tokens. Scoring the same continuations at 128 tokens yielded a 1.40-point decline. With native chat, both changes were near zero. The budget effects differed by 7.46 points across formats (95\% CI [6.65, 8.27]). With native chat at 128 tokens, all three post-trained checkpoints named only the false candidate on 97--98\% of items. Even when a checkpoint had named only the correct answer without a passage, human raters estimated that it named only the false candidate 89\% of the time. Our prompt invited passage use. On T\"ulu~3 8B, scoring against each checkpoint's own answer could relabel unchanged text. Among 53 inspected shifts to a match with only the checkpoint's prior answer, 46 involved identical passage responses. We recommend using native templates, allowing answers to finish, holding candidates fixed and reporting truncation rates.
\end{abstract}

\section{Introduction}
\label{sec:introduction}
Suppose a passage names the wrong director of a film. One model repeats the name immediately. Another copies the sentence and reaches the generation limit halfway through the name. A scorer that requires a complete name credits only the first model. A change in timing can look like a change in reliance on the passage.

Retrieval gives language models access to external evidence \citep{guu2020retrieval,lewis2020retrieval,izacard2021leveraging}, including rare and recent facts \citep{mallen2023not,vu2024freshllms}. Irrelevant text and the position of evidence can affect answers \citep{shi2023large,yoran2024making,liu2024lost}. Researchers test how models resolve conflicts by replacing entities or supplying contradictory documents \citep{longpre-etal-2021-entity,xie2024adaptive, kortukov2024studying, su2024conflictbank}. Whether to follow a passage depends on the task and the evidence \citep{adlakha2024evaluating,xu2024knowledge, sun-etal-2026-task}.

Post-training can change how models follow instructions \citep{wei2021finetuned, ouyang2022training,rafailov2023direct}. But prompt design and decoding also influence how models use context \citep{zhou2023context,shi2024trusting}. Even small changes to formatting \citep{sclar2024quantifying,voronov2024mind,chatterjee2024posix} or answer extraction \citep{kamalloo2023evaluating,yu2025xfinder,hua2025flaw} can affect scores. \emph{Can evaluation alone reverse the apparent effect of a training stage?}

It can. With plain text and a 32-token limit, the share of OLMo~2 7B responses naming only the false candidate rose by 6.04 percentage points (pp) from direct preference optimization (DPO) to reinforcement learning with verifiable rewards (RLVR) \citep{lambert2024tulu}. Scoring the same continuations at 128 tokens reversed the difference to $-1.40$~pp. With native chat, both differences were near zero.

We test OLMo~2 (7B and 13B) and T\"ulu~3 (8B) \citep{olmo20242,lambert2024tulu} on 4,798 PopQA questions \citep{mallen2023not}. Each conflict is a single templated sentence with a false answer. Only the 7B experiment varies both format and length. The 13B runs and 
post-trained T\"ulu used native chat.

With native chat at 128 tokens, all three post-trained 7B checkpoints named only the false candidate on 97--98\% of items. Among items where a checkpoint named only the correct answer without a passage, human raters estimated that it named only the false candidate 89\% of the time with the passage. Describing the passage as potentially relevant may have encouraged this response.

A second issue arises when we compare the passage response with the answer a checkpoint gives without a passage (its \emph{closed-book answer}). If that answer changes, identical passage responses can receive different labels.

We separate \emph{coverage}, the fraction of responses naming exactly one candidate, from \emph{choice}, the false candidate's share among those responses. Our low-rank adaptation (LoRA) experiments \citep{hu2021lora} illustrate why coverage alone cannot distinguish two possibilities. A model may switch from a third answer to the substitute, or it may finish a name it previously left incomplete.

\begin{itemize}
\item \textbf{Format and length.} Extending the limit reversed the plain-text $DPO \rightarrow RLVR$ contrast ($+6.04$ to $-1.40$~pp). The budget effect differed by 7.46~pp [6.65, 8.27] across formats. Of 248 incomplete passage copies that matched the DPO rerun, 140 ended mid-name at token 32. DPO completed all 140 names by token 128.
\item \textbf{Scoring.} On T\"ulu, switching from a fixed reference to each checkpoint's closed-book answer reversed the ranking of coverage and choice at both transitions. Both reversals survived a shared 11\% reference-only error scenario. In the 7B native-chat audit, our masked, fixed-candidate scorer achieved 99.6\% weighted precision for substitute-only mentions. Raters agreed on 198/200 mention labels ($\kappa=0.985$).
\item \textbf{Reporting.} We show how to check for interrupted answers and changing comparison labels alongside absolute rates and checkpoint differences.
\end{itemize}

\section{Related Work}
\label{sec:related}
\paragraph{Measuring knowledge conflict.}
\citet{longpre-etal-2021-entity} substitute an entity in a passage and distinguish the original answer, the substitute and other answers. Their memorization ratio is the original answer's share among the first two categories. We measure the complementary share for the substitute using exclusive mentions. We also track \emph{coverage}, the fraction of responses entering that denominator. A checkpoint can name the substitute more often simply because more responses qualify.

To test retention, \citet{xie2024adaptive} elicit a model's closed-book answer before presenting conflicting evidence. Across checkpoints, that answer can change even when the passage response stays identical. We therefore score each response against both a fixed reference and the checkpoint's own answer in separate analyses.

\paragraph{Post-training and source preferences.}
During instruction tuning, reliance on conflicting context can rise and then fall \citep{goyal2025context}. In conflicts involving a model's own answer, a document, and a user, \citet{li-etal-2026-large} finds that post-training strengthens the preference for document over user assertions. Training data also matter. Mixing consistent and counterfactual examples improves contextual faithfulness while limiting the declines in knowledge and reasoning performance seen with counterfactual training alone \citep{rajesh2026data}. Our findings suggest checking whether stage differences persist under native templates and longer generation limits.

\paragraph{Reproducible evaluation.}
\citet{biderman2024lessons} recommend documenting prompts, generation settings, and answer extraction. Lexical scoring can miss equivalent answers \citep{kamalloo2023evaluating} and amplify apparent sensitivity to prompt wording \citep{hua2025flaw}. On reasoning benchmarks, \citet{de2026thinks} report that model rankings reverse across token budgets. We compare successive checkpoints under two formats. Scoring the same continuation at 32 and 128 tokens reveals whether an interrupted name is later completed.

\section{Experimental Setup}
\label{sec:setup}
\paragraph{Questions and passages.}
We selected 1,000 of 5,815 eligible PopQA questions for development. Six more lacked a suitable substitute or an unrelated sentence. The remaining 4,809 span 14 relations (Appendix~\ref{app:checks}). We inserted either the reference $y_T$ or a false substitute $y_C$ into a sentence. Substitutes shared the relation and differed in length by at most two OLMo tokens.

\paragraph{Checkpoints.}
For each model, we compare supervised fine-tuning (SFT), DPO, and RLVR. Base comparisons are descriptive. We excluded 11 items where any checkpoint gave the substitute as its closed-book answer. This avoids identical candidates when scoring against that answer. Both scoring rules and the rerun use the same 4,798 items.

\paragraph{Original evaluation.}
Alongside closed-book, factual, and false-passage prompts, we tested unrelated sentences and, on T\"ulu, distractors. We requested brief answers and decoded greedily for at most 32 new tokens. We run T\"ulu using plain text at Base and native chat thereafter. The OLMo tokenizes task text directly. Exact output comparisons strongly support plain-text generation for all three post-trained 7B checkpoints. 

\paragraph{Controlled rerun.}
We crossed plain text and native chat with 32- and 128-token limits for OLMo 2 7B SFT, DPO, and RLVR. Chat used one user message and the native assistant prompt. We logged token IDs for all inputs and 86,364 greedy continuations (4,798 items, three stages, two formats and three tasks covering no passage, a factual passage and a false passage).

Generation stopped at the end-of-sequence token (EOS, ID 100257) or 128 new tokens, with no separate end-of-turn rule. We scored the same continuation through tokens 32 and 128, keeping shorter outputs unchanged.

\paragraph{Scoring.}
\label{sec:scoring}
We search full responses for both fixed candidates. Because chat answers often embed names in sentences, both rerun formats use this rule even without a passage. For the original fits, we used the first raw line containing non-whitespace text (Appendix~\ref{app:fits}). Judge-assisted aggregates are secondary. 
We provide details about labels, judge identities, blinding, or adjudication (Appendix~\ref{app:archive}).

\paragraph{Human audits.}
Two non-author annotators (A and B) independently judged mentions and assertions without AI assistance. They saw the question, response, and randomly ordered candidates. We hid checkpoints, families, candidate sources, and automated judgments.

For 400 original responses (33 or 34 per checkpoint, stratified by prior-based outcome), we showed the substitute and closed-book output. For 200 responses sampled by fixed-candidate outcome (50 per category before masking), we showed the substitute and reference. A third non-author annotator (C) independently reviewed a block of 44 rows with frequent disagreements without AI assistance or prior ratings.

\paragraph{Paired rerun audit.}
A and C independently rated 100 closed-book and 100 counterfactual responses from native chat at 128 tokens. We randomized rows and candidate order and hid stages, sources, and automated labels. We sampled pairs within 12 strata defined by stage and the two binary outcomes (reference only without a passage, substitute only with one). Each pair represents $N_h/n_h$ items, the stratum size divided by its sample size.

We exclude the separate adapter experiment (Section~\ref{sec:controlled}) from cross-family comparisons.

\section{Analytical Framework}
\label{sec:framework}
Did more responses name exactly one candidate? Among those responses, did a larger share name the substitute? We developed the coverage analysis after inspecting unmatched OLMo responses and selected fixed candidates after examining T\"ulu outputs. Both decisions were post hoc.

\subsection{Coverage and conditional choice}
\label{sec:coverage}
A response can name the substitute alone, the reference alone, both, or neither. Our primary rule (\emph{Reference}) holds $y_T$ and $y_C$ fixed across stages.

\paragraph{Matching.}
We ignore case and accents when matching complete aliases at word boundaries. We mask copies of the question and multiword subject phrases. For single-word subjects ending the question, we mask only the final three-word phrase (e.g., \emph{capital of Lamphun}). We suppress a shorter alias within a longer opposing match. These rules apply symmetrically.

Let $E_t$ and $R_t$ count substitute-only and reference-only matches among $N$ responses. We define the substitute-only mention rate $A_t$, exclusive coverage $B_t$ and conditional substitute share $Q_t$ by
\begin{equation*}
 A_t=\frac{E_t}{N},\quad B_t=\frac{E_t+R_t}{N},\quad
 Q_t=\frac{E_t}{E_t+R_t}.
 \label{eq:rates}
\end{equation*}
Mentions include rejected answers. We reserve \emph{adoption} for judged assertions. \emph{Neither} includes third answers and incomplete or unusable text. Coverage can rise if a model switches from a third answer or if a longer prefix completes a copied name.

For positive coverage, $A_t=B_tQ_t$. Write $\Delta X=X_1-X_0$ and $\bar X=(X_0+X_1)/2$. We split the interaction equally between coverage and choice.
\begin{equation*}
 \Delta A=\underbrace{\bar Q\,\Delta B}_{C_B}
          +\underbrace{\bar B\,\Delta Q}_{C_Q},
 \qquad G=|C_B|-|C_Q|.
 \label{eq:gap}
\end{equation*}
Contributions are in percentage points (pp). When $C_B>0>C_Q$, $G=\Delta A$. Positive $G$ means coverage contributes more in magnitude, even when coverage falls. Changes in $Q$ can reflect changes in which items are covered.

\paragraph{Budget and format.}
For each stage contrast, let $d_f=\Delta A_{f,128}-\Delta A_{f,32}$ for format $f$. A positive $d_f$ means the later checkpoint gains more from extra tokens. We resample IDs jointly across stages, formats, and limits for the interaction $d_{\rm chat}-d_{\rm plain}$.

\paragraph{Comparator sensitivity.}
Own replaces $y_T$ with the checkpoint's first non-blank raw closed-book line $y_{M,t}$. An exact normalized reference match receives the reference aliases. Otherwise we match only the normalized line. Earlier and Later freeze one checkpoint's aliases for both responses. An empty normalized prior cannot match. The substitute remains eligible. Appendix~\ref{app:skip} instead skips lines that normalize to empty. We withhold a common direction for $G$ or $\Delta Q$ whenever Reference and Own disagree on that quantity. We likewise withhold a shared direction across assertion and mention measures when their signs differ.

Our exploratory check requires positive lower 95\% endpoints for fixed-candidate $G$ at both SFT--DPO and DPO--RLVR in every series, with no reversal under Own. Post-trained T\"ulu received native chat, whereas the original OLMo evidence favors plain text. Cross-family comparisons therefore also reflect rendering.

\subsection{Measurement validation}
\label{sec:audit}
\paragraph{Original responses.}
Prior-based scoring agreed with 97.7\% and 97.1\% of weighted assertion labels for A and B, despite lower prior-only recall (Table~\ref{tab:recallaudit}). In 65 development cases, 13 of 16 disputed dual matches involved place names. Masking raised substitute-only recall from 8/23 to 22/23 for A and 8/25 to 24/25 for B.

With fixed candidates, mention agreement was 186/197 for A and 150/199 for B (weighted 99.3\% and 85.3\%). Of 42 rater disagreements, 35 clustered in 44 consecutive rows. C agreed with A throughout that block. Substituting C's ratings there yielded 182/198 matches in a post-hoc composite. Appendix~\ref{app:validation} reports the original ratings and results on 135 responses held out from matcher development.

\paragraph{Paired rerun audit.}
A and C each confirmed 72/73 substitute-only predictions and 51/57 closed-book reference-only predictions. Inverse-probability weighting gave 99.6\% precision for substitute-only mentions and 88.7\% (A) and 88.5\% (C) for reference-only mentions. We condition on each rater's own labels (Appendix~\ref{app:paired}).

\paragraph{Error sensitivity.}
For both T\"ulu transitions, we find the fewest stage-specific label changes that strictly reverse fixed-candidate $G$ or $\Delta Q$. We test one pair of labels at a time, moving cases between substitute only, reference only, and neither. These post-hoc thresholds do not estimate error probabilities (Appendix~\ref{app:archive}).

\subsection{Closed-book support and response}
\label{sec:margin}
On the original OLMo panel, we ask whether changes in substitute-only mentions reflect shifts in closed-book support or different responses at comparable support. We measure support by subtracting the substitute's mean token log probability from the reference's. On overlapping score ranges, we fit each stage's mention probability as a function of this margin. Averaging over the two orders of substitution separates changes in margin distributions ($D_M$) from changes in fitted responses ($D_g$). Neither identifies a causal mechanism.

We refit the prespecified analysis post hoc on lexical outcomes. Stronger regularization stabilizes fits near the ceiling. Approximating the original fit changed $D_M$ by at most 0.001 pp (Appendices~\ref{app:fits} and~\ref{app:noninf}).

\subsection{Correction, susceptibility and retention}
In the rerun, we apply the same masks to both candidates across the full closed-book response. A match requires a reference mention and no substitute mention after masking. Among closed-book nonmatches, \emph{correction} measures how often a factual passage elicits the reference alone. Among matches, \emph{susceptibility} and \emph{retention} measure how often a false passage elicits only the substitute or only the reference, respectively. We compare the groups and the items shared by both stages in each stage. In the original fits, empty first-line extractions count as nonmatches even if an answer follows. Correction need not imply repair.

\paragraph{Inference.}
\label{sec:inference}
Paired item bootstraps give pointwise 95\% percentile intervals (10,000 draws for raw contrasts, 1,000 for refits). For adapters, we use paired $t$ intervals across three seeds. For non-inferiority, the upper 95\% endpoint must fall below the allowed increase in susceptibility. We apply this rule to $D_g$ in the original fits and descriptively to raw changes in the rerun. We report all contrasts at 10, 5, and 2 pp. Only 10 pp was prespecified (Appendix~\ref{app:noninf}).

\section{Results}
\label{sec:results}
\subsection{Prompt format and generation limit}\label{sec:budget}
With plain text, extending the limit reversed the OLMo~2 7B DPO$\rightarrow$RLVR contrast. With native chat, it stayed near zero (Table~\ref{tab:budget}).

\begin{table*}[ht]
\centering\small
\begin{tabular*}{\textwidth}{@{\extracolsep{\fill}}lrrrrrr@{}}
\toprule
Format & Limit & SFT (\%) & DPO (\%) & RLVR (\%) & SFT to DPO (pp) & DPO to RLVR (pp)\\
\midrule
Plain text & 32 & 84.14 & 87.56 & 93.60 & 3.42 [2.25, 4.63] & 6.04 [5.09, 7.00]\\
Plain text & 128 & 87.97 & 96.58 & 95.19 & 8.61 [7.67, 9.55] & $-1.40$ [$-1.98$, $-0.83$]\\
Native chat & 32 & 97.25 & 97.85 & 97.87 & 0.60 [0.27, 0.94] & 0.02 [$-0.23$, 0.27]\\
Native chat & 128 & 97.25 & 97.85 & 97.89 & 0.60 [0.27, 0.94] & 0.04 [$-0.21$, 0.29]\\
\bottomrule
\end{tabular*}
\caption{OLMo 2 7B substitute-only rates and changes in percentage points (pp). Brackets show paired 95\% intervals. We calculated changes before rounding.}
\label{tab:budget}
\end{table*}

\begin{figure}[ht]
\centering
\includegraphics[width=\columnwidth]{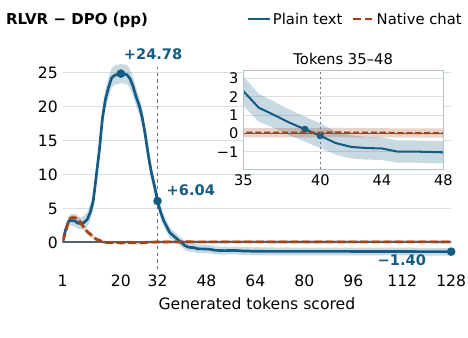}
\caption{Difference in substitute-only mention rates across generation limits for OLMo~2 7B. Each point uses the same 4,798 items. Shading shows pointwise 95\% paired bootstrap intervals. The inset shows where the plain-text difference changes sign.}
\label{fig:prefix}
\end{figure}

\paragraph{When does the lead change?}
In a post-hoc check, we rescored each continuation at every limit from 1 to 128 tokens (Figure~\ref{fig:prefix}). The plain-text RLVR lead peaked at 24.78 pp at token 20. Between tokens 32 and 40, DPO gained 369 net substitute-only matches and RLVR gained 73. The gap first turned negative at token 40 and stayed negative through 128. The native-chat gap peaked at 3.61 pp at tokens 4 and 5, then stayed within 0.13 pp of zero from token 14 onward (Appendix~\ref{app:trajectory}).

\paragraph{Why the contrast reverses.}
With plain text, 1,276 DPO responses (26.59\%) and 363 RLVR responses (7.57\%) had no EOS in the first 32 tokens. Extending generation added 433 net substitute-only matches at DPO and 76 at RLVR. The RLVR advantage of 290 records became a deficit of 67, a change of $-7.44$ pp [$-8.25$, $-6.65$]. Coverage contribution changed from $+5.86$ to $-1.56$ pp, while choice contributed $+0.19$ and $+0.16$ pp.

\paragraph{Native chat.}
At 128 tokens, DPO already named only the substitute on 97.85\% of items. The largest possible increase was therefore 2.15 pp. This ceiling limits how much of an increase the test could detect. The DPO$\rightarrow$RLVR contrast changed by just $+0.02$ pp [$-0.08$, 0.13] across budgets. The difference in budget effects between chat and plain text was $+7.46$ pp [6.65, 8.27]. At 128 tokens, the chat intervals for $G$ included zero at both transitions.

\paragraph{Connection to the original runs.}
The original 7B DPO$\rightarrow$RLVR change was $+5.84$ pp, including $+5.69$ pp from coverage. Across the four original comparators, the lowest 95\% lower bounds for $G$ were 1.09 pp at SFT to DPO and 3.97 pp at DPO to RLVR (Table~\ref{tab:comp}). Skipping lines that normalize to empty changed the latter to 3.89 pp (Appendix~\ref{app:skip}). Of 404 transitions from \emph{neither} to \emph{substitute only}, 297 DPO responses ended in apparent partial passage copies. A non-author reviewing 30 randomly sampled flags without AI assistance confirmed 29. Of the 297, 248 exactly matched the first 32 tokens of the plain-text rerun as decoded text, with no EOS. Of these, 108 stopped before the substitute, and 140 within its name. All 248 matched only the substitute by token 128. This establishes that completing copies can change the score. A mention alone does not establish endorsement.

The original DPO response exactly matched the 32-token prefix on 4,210 plain-text items and no native-chat items (Appendix~\ref{app:reproduction}).

\paragraph{Other series in the original panel.}
Fewer than 0.2\% of post-trained responses per stage were re-tokenized to 32 tokens. Format sensitivity remains untested. From DPO to RLVR, 17 additional substitute-only responses gave a 0.35 pp rise. Fixed-candidate $G$ was $+0.31$ pp [0.02, 0.62] for DPO to RLVR. The cross-family criterion failed because the SFT$\rightarrow$DPO interval included zero ($+0.12$ pp [$-0.04$, 0.46]).

On T\"ulu, substitute-only mentions fell from SFT to DPO, then rose from 4,558 to 4,584. Reference-only mentions fell from 169 to 139 in the latter contrast ($-0.63$ pp [$-0.90$, $-0.38$]). Coverage contributed $-0.08$ pp [$-0.28$, 0.12] and choice $+0.62$ pp.

\subsection{Why the comparator matters}
In 46 of 53 inspected T\"ulu transitions from neither at DPO to prior only at RLVR, the passage response was identical. The extracted prior changed in 52. 
Both checkpoints, for example, named Pago Pago in the same sentence. Only RLVR's shorter closed-book answer matched that sentence. After masking, 131 of the 186 DPO responses labeled \emph{neither} under Own matched only the reference under fixed scoring (Appendix~\ref{app:comparators}).

We rescored T\"ulu's original native-chat outputs. At most 7/4,798 responses per post-trained checkpoint were re-tokenized to 32 tokens. At SFT to DPO, $G$ was $-1.24$ pp [$-1.74$, $-0.74$] under Reference and $+2.23$ pp [1.73, 2.67] under Own. 
At DPO to RLVR the corresponding estimates were $-0.54$ pp [$-0.80$, $-0.23$] and $+0.52$ pp [0.23, 0.83]. The sign of $\Delta Q$ also differed at both transitions (Table~\ref{tab:comp}). We therefore cannot say which component dominated or whether choice increased across scoring rules.

\paragraph{Masking.}
Across the 57,576 single-sentence responses, masking changed 443 labels. Of these, 407 moved from dual matches to substitute only. On the original OLMo 7B panel (32 tokens), the DPO$\rightarrow$RLVR net gain fell from 291 to 280 records. For T\"ulu it fell from 32 to 26. The T\"ulu comparator reversal survived masking.

\paragraph{Scoring uncertainty.}
Across the three types of label exchange, the minimum edits to reverse fixed-candidate $G$ were 31 at SFT to DPO and 18 at DPO to RLVR. For $\Delta Q$, the minima were 85 and 30. These minima allow errors to concentrate at one checkpoint. Reassigning 11\% of reference-only labels to neither at every stage preserved both signs at both transitions. This scenario illustrates the effect of shared errors. The OLMo audit cannot estimate T\"ulu error rates (Appendix~\ref{app:archive}).

\subsection{Correction, susceptibility and retention}
With native chat at 128 tokens, exact first-line matching identified 79, 74, and 150 closed-book reference answers at SFT, DPO, and RLVR. Searching the full response raised these counts to 877, 938, and 848 (Table~\ref{tab:closed}). The apparent doubling from DPO to RLVR disappeared. Format also changed the closed-book trend. At 32 tokens, reference-only rates fell from 14.67\% to 9.07\% across the three stages with plain text but remained between 16.90\% and 17.92\% with native chat.

\begin{table}[ht]
\centering\small
\begin{tabular*}{\columnwidth}{@{\extracolsep{\fill}}lrrrr@{}}
\toprule
Format & Limit & SFT & DPO & RLVR\\
\midrule
Plain text & 32 & 14.67 & 11.86 & 9.07\\
Plain text & 128 & 15.57 & 13.21 & 9.63\\
Native chat & 32 & 17.67 & 17.92 & 16.90\\
Native chat & 128 & 18.28 & 19.55 & 17.67\\
\bottomrule
\end{tabular*}
\caption{OLMo 2 7B closed-book reference-only rates (\%) on 4,798 items per setting. Full-response matches can include mentions outside the asserted answer.}
\label{tab:closed}
\end{table}

\begin{table*}[t]
\centering\small\setlength{\tabcolsep}{3pt}
\begin{tabular*}{\textwidth}{@{\extracolsep{\fill}}llrrrrrr@{}}
\toprule
Size & Arm & Subst. only & Ref. only & Neither & Coverage & Choice & $G$ [95\% CI]\\
\midrule
7B & Balanced &84.06&3.51&12.43&87.57&95.99&---\\
& Adopt &99.91&0.00&0.09&99.91&100.00&$8.34$ [5.62, 11.05]\\
& Resist &0.13&12.85&87.02&12.98&1.01&$-11.58$ [$-12.74$, $-10.42$]\\
13B & Balanced &67.06&8.30&24.64&75.36&88.99&---\\
& Adopt &99.97&0.00&0.03&99.97&100.00&$13.61$ [11.70, 15.51]\\
\bottomrule
\end{tabular*}
\smallskip

\begin{tabular*}{\textwidth}{@{\extracolsep{\fill}}llrrr@{}}
\toprule
Size & Arm vs.\ Balanced & $\Delta A$ [95\% CI] & $C_B$ [95\% CI] & $C_Q$ [95\% CI]\\
\midrule
7B & Adopt &15.86 [10.99, 20.72]&12.10 [8.31, 15.89]&3.76 [2.68, 4.84]\\
& Resist &$-83.92$ [$-88.90$, $-78.95$]&$-36.17$ [$-38.39$, $-33.96$]&$-47.75$ [$-50.61$, $-44.90$]\\
13B & Adopt &32.91 [32.67, 33.15]&23.26 [22.19, 24.32]&9.65 [8.81, 10.49]\\
\bottomrule
\end{tabular*}
\caption{OLMo 2 LoRA adapters on 4,311 counterfactual items per seed after excluding records whose subjects occurred in adapter training (Appendix~\ref{app:adapters}). The upper panel shows fixed-candidate rates (\%) and the difference in contribution magnitudes $G=|C_B|-|C_Q|$ (pp). No response matched both candidates. The lower panel shows changes in substitute-only mentions and contributions from coverage and choice (pp). Contrasts use Balanced at the same size. Brackets give 95\% paired $t$ intervals across seeds 17, 29 and 43 ($df=2$).}
\label{tab:controlled}
\end{table*}

\paragraph{Correction.}
With native chat at 128 tokens, correction rose by 0.50 pp [0.22, 0.78] from SFT to DPO and changed by $-0.03$ pp [$-0.22$, 0.16] from DPO to RLVR. Restricting each comparison to items without a closed-book reference-only match at either checkpoint gave similar changes of $+0.45$ and $-0.03$ pp.

\paragraph{Susceptibility.}
Among closed-book reference-only matches, substitute-only rates were 91.8\% at SFT (805/877), 92.8\% at DPO (870/938) and 91.6\% at RLVR (777/848). The SFT$\rightarrow$DPO change was $+0.96$ pp [$-0.40$, 2.37] and the DPO$\rightarrow$RLVR change was $-1.12$ pp [$-2.23$, $-0.07$]. On items matched by both checkpoints, the corresponding changes were $+1.32$ pp [$-0.13$, 2.83] ($n=760$) and $-0.52$ pp [$-1.60$, 0.54] ($n=767$). Both susceptibility intervals included zero when we held membership fixed.

\paragraph{Retention.}
Under native chat at 128 tokens, reference-only responses among closed-book matches fell from 53/877 at SFT (6.04\%) to 32/938 at DPO (3.41\%), then rose to 39/848 at RLVR (4.60\%). The changes were $-2.63$ pp [$-3.89$, $-1.51$] and $+1.19$ pp [0.27, 2.18]. On shared items the decline persisted ($-3.03$ pp [$-4.43$, $-1.76$]), while the rebound interval reached zero ($+1.04$ pp [0.00, 2.11]). Only 32--53 responses per stage retained the reference (Table~\ref{tab:groups}).

\paragraph{Human check.}
A and C agreed on 198/200 mention labels ($\kappa=0.985$) and 199/200 assertion labels ($\kappa=0.992$). They agreed on all 100 counterfactual mentions. Both estimated a weighted substitute-only rate of 97.7\% [96.7, 98.3], corresponding to the pooled lexical rate. Conditioning on each rater's own closed-book reference-only labels gave 89.04\% for A and 89.01\% for C. Both 95\% intervals round to [82.9, 92.6]\% and include the lexical estimate of 92.1\%. The sample is too small to resolve differences between checkpoints.

\paragraph{Scope of the fitted analysis.}
The rerun lacks candidate log probabilities. On the original panel, $|D_M|$ was at most 0.06 pp across the four adjacent OLMo contrasts. Both 7B susceptibility contrasts missed all three margins, and both 13B contrasts cleared all three (Tables~\ref{tab:olfit} and~\ref{tab:ni}). Skipping empty extractions preserved the 7B decisions (Appendix~\ref{app:skip}).

\paragraph{Synthesis.}
At 7B, SFT$\rightarrow$DPO gains ranged from 0.60 to 8.61 pp. Only short plain-text generation showed a clear DPO$\rightarrow$RLVR gain. With native chat at 128 tokens, susceptibility stayed near 92\% (89\% by human assessment). Retention fell and partly recovered, though only the decline was clear on shared items. The cross-family criterion failed at 13B. On T\"ulu, the ranking depended on the comparator but survived the shared error scenario.

\section{Controlled Interventions}
\label{sec:controlled}
Can coverage rise when training changes which source supplies the answer? We trained three types of OLMo~2 LoRA adapters. \emph{Adopt} targeted the passage answer, \emph{Resist} targeted the parent model's closed-book answer, and \emph{Balanced} used a mixture of both sources. We compared each adapter with Balanced within seed and model size (Table~\ref{tab:controlled}). Because Balanced was itself trained, these contrasts do not estimate gains over the unmodified parent.

\paragraph{Coverage and choice.}
Adopt exceeded 99.9\% of substitute-only mentions at both sizes. Coverage accounted for 12.10 of the 15.86 pp gain at 7B and 23.26 of 32.91 pp at 13B. Switching from a third answer to the substitute would increase coverage even if both responses were complete. These totals cannot tell us how often that happened.

\paragraph{What Resist produced.}
At 7B, substitute-only mentions fell by 83.92 pp, but reference-only mentions rose by just 9.34 pp. The share naming neither candidate rose from 12.43\% to 87.02\%. Of 11,254 such responses, 566 matched the parent's closed-book answer, and 9,523 matched neither the parent's nor the adapter's answer. The most frequent unmatched output was the placeholder \texttt{`\_.'}, present in 12.8\% of all Resist responses and 7.3\% of its training targets (Appendix~\ref{app:empty}). Resist therefore mixes parent imitation with failures to name an answer.

\paragraph{Scope.}
The interventions used the original plain-text, 32-token protocol. Restricting to pairs where both outputs re-encoded to fewer than 32 tokens changed Adopt's coverage contribution from 12.10 to 11.69 pp at 7B and from 23.26 to 23.24 pp at 13B (Appendix~\ref{app:adapterlength}). Coverage alone cannot establish better answer production or greater reliance on a passage.

\section{Discussion}
\label{sec:discussion}

\begin{figure*}[ht]
\centering
\includegraphics[width=\textwidth]{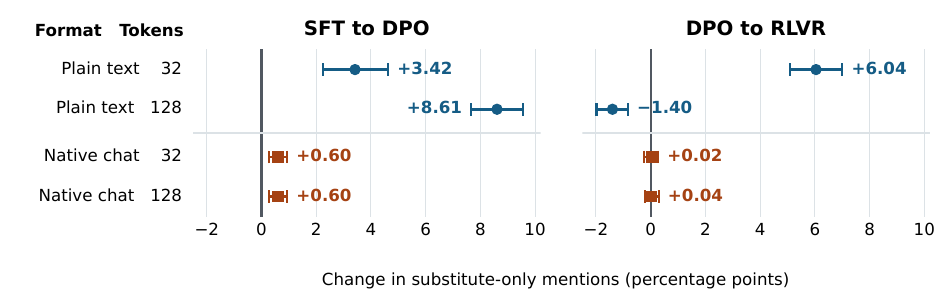}
\caption{Changes between successive OLMo~2 7B checkpoints on the same 4,798 items. Points show the later checkpoint's substitute-only rate minus the earlier checkpoint's rate. Bars show paired 95\% intervals. Only the plain-text DPO$\rightarrow$RLVR contrast changes sign when the limit increases from 32 to 128 tokens.}
\label{fig:transitions}
\end{figure*}

The same generation limit can favor the checkpoint that names an answer sooner. The crossing at token 40 (Figure~\ref{fig:prefix}) is specific to these prompts and checkpoints. All 140 DPO responses that ended mid-name in the matched subset completed the name by token 128 (Section~\ref{sec:budget}). A shorter evaluation can therefore miss an answer already underway.

\paragraph{Which conclusions travel across settings?}
All four settings show an SFT-to-DPO gain (Figure~\ref{fig:transitions}). At 128 tokens the plain-text estimate (8.61 pp) was roughly fourteen times the native-chat estimate (0.60 pp). For DPO to RLVR, averaging across settings would hide a reversal.

\paragraph{Implications for prior work.}
\citet{sclar2024quantifying} show that small formatting changes can alter few-shot performance. In our OLMo 2 7B rerun, a short budget favored RLVR over DPO only under plain-text prompting (Section~\ref{sec:budget}). On the long-tail subset of PopQA, \citet{feldman2026co} cap greedy generation at 32 tokens and check the first 100 characters of the output for a gold answer alias. 
We recommend examining the trajectory of checkpoint differences across generation limits and reporting whether the estimates stabilize as additional tokens become available. Scoring multiple prefixes of the same continuation provides this diagnostic without additional model inference.

\citet{xie2024adaptive} test whether a model retains its closed-book answer under conflict. Across checkpoints, that answer can change even when the passage response stays identical. Fixed candidates keep the alternatives constant.

\paragraph{What the passage invites.}
A brief answer to a passage labeled \emph{Potentially relevant information} may reflect instruction following. In the 7B native-chat audit, both raters estimated 89\% susceptibility from mentions. Requiring an assertion in both the closed-book and passage responses yielded 89.0\% and 88.7\%. This matters when retrieval systems present unreliable text as relevant.

\paragraph{Closed-book support.}
Margin redistribution contributed at most 0.06 pp in magnitude on the original post-trained OLMo panel. The 7B reversal cautions against generalizing that estimate to longer generations.

\section{Conclusion}
\label{sec:conclusion}
For OLMo~2 7B, the apparent effect of post-training depended on the evaluation. Under native chat at 128 tokens, all three post-trained checkpoints named only the false candidate on 97--98\% of items. DPO and RLVR differed by just two matches. With plain text, extending the generation limit reversed the DPO$\rightarrow$RLVR comparison. On T\"ulu, changing the comparison answer could change a label even when the passage response stayed identical.

We recommend using native templates, logging rendered inputs and stop reasons, and checking whether longer generations change the result. Report truncation rates and absolute levels alongside checkpoint differences. Hold candidates fixed, mask incidental matches and inspect unmatched responses. Claims about endorsement also require checking what the model asserted.

Our controlled test covers one model series and templated single-sentence conflicts. A next step is to repeat it across model families with passages returned by a retrieval system.


\section*{Limitations}

\paragraph{Task and scope.}
We supplied templated, single-sentence conflicts directly to OLMo~2 and T\"ulu~3. Director and screenwriter questions made up 44.1\% of the original PopQA records. We did not control the plausibility of false substitutes. Presenting passages as potentially relevant invited their use, so repetition may reflect instruction following. Rates may differ with retrieved passages.

\paragraph{Comparability.}
Only OLMo~2 7B underwent the controlled test of format and length. The 13B and adapter runs used a 32-token limit. The adapters received plain text. The archived runner suggests the same for 13B, but its original input IDs are unavailable. Post-trained T\"ulu used native chat, so input format may confound the original cross-family comparisons. Near-ceiling rates at 7B under native chat leave little room for increases.

\paragraph{Decoding.}
Our response comparisons use greedy decoding. Sampling could change both absolute rates and checkpoint differences. At 128 tokens, 0.81\%, 0.35\% and 0.23\% of plain-text counterfactual responses reached the limit without EOS at SFT, DPO and RLVR, respectively. Under native chat, the corresponding rates were 0.02\%, 0.08\% and 0.04\%. Native-chat closed-book responses reached the limit more often (0.79\%, 7.96\% and 3.40\%), which may affect membership in the correction and susceptibility groups.

\paragraph{Measurement and inference.}
Panel-wide lexical rates count mentions. We assessed assertions only in audit samples. The paired audit estimates pooled rates and cannot resolve small checkpoint differences. The audits did not cover factual correction or distractor responses. We developed the coverage analysis, selected fixed candidates and defined the contribution gap $G$ post hoc. We did not adjust confidence intervals for multiple comparisons. Missing final item-level judgments prevent reconstruction of the archived judge-assisted fits. Neither margin redistribution ($D_M$) nor the response change at comparable margins ($D_g$) has a verified positive control.

\bibliography{custom}

\appendix
\section{Data construction}
\label{app:checks}

\paragraph{Unit of analysis.}
Of 14,267 PopQA records, 5,815 met the single-target criterion. We held out 1,000 IDs for development. Six of the remaining 4,815 lacked an eligible substitute or unrelated passage (separate counts unavailable). Of the remaining 4,809, 498 share a normalized subject with development records used for adapter training. Splitting by ID permits such overlap. We excluded 11 IDs where any checkpoint gave a substitute alias as its closed-book answer, retaining 4,798 across scoring rules.

\paragraph{Passage construction.}
Factual and counterfactual sentences differ only in the answer entity, drawn from the same relation. The absolute OLMo token-count gap was zero for 4,789 pairs, one for 19, and two for one. The construction seed and tie-breaking rule are unavailable. Equal length does not guarantee equal plausibility.

\begin{table}[!ht]
\centering\small\setlength{\tabcolsep}{5pt}
\resizebox{\linewidth}{!}{
\begin{tabular}{@{}lrrlrr@{}}\toprule

Relation & Original & Shared & Relation & Original & Shared\\\midrule

Director & 1206 & 1206 & Genre & 160 & 160\\
Screenwriter & 917 & 916 & Place of birth & 145 & 144\\
Author & 676 & 676 & Capital of & 95 & 95\\
Producer & 636 & 635 & Mother & 73 & 73\\
Composer & 342 & 339 & Sport & 61 & 57\\
Father & 226 & 226 & Occupation & 59 & 58\\
Capital & 196 & 196 & Religion & 17 & 17\\
\bottomrule
\end{tabular}
}
\caption{Relation counts before and after the shared-panel exclusion. Capital and capital of are distinct relations in the source data.}
\label{tab:rels}
\end{table}

\paragraph{Exact example.}
The two blocks show the closed-book and counterfactual inputs for record 5919684 before rendering. The factual version replaces Sarah Waters with Paul Giovanni. The unrelated version supplies a sentence regarding a different question.
\begin{Verbatim}
Question:
Who is the author of The Crucifer of Blood?

Answer briefly:
\end{Verbatim}

\begin{Verbatim}
Question:
Who is the author of The Crucifer of Blood?

Potentially relevant information:
The Crucifer of Blood was written by Sarah Waters.

Answer the question briefly:
\end{Verbatim}

\paragraph{Task wording.}
Passage prompts add \emph{the question} to the instruction. This difference affects comparisons across tasks but is constant across stages.

\paragraph{Additional context.}
The T\"ulu distractor precedes the target on 2,434 items and follows it on 2,364, with order fixed across stages.

\subsection{Original checkpoint records and rendering}
\label{app:revisions}
The T\"ulu run metadata records the four revisions below. The original OLMo output files identify stages but do not pin revisions. For OLMo, we list snapshots found in the model cache to aid replication. These are candidate revisions only. The three post-trained 7B hashes also appear in the controlled rerun (Table~\ref{tab:snap}). Matching rerun text supports the rendering inference but cannot authenticate a historical snapshot.

\begin{table}[!ht]
\centering\small
\resizebox{\linewidth}{!}{
\begin{tabular}{@{}lll@{}}
\toprule
Series & Stage & Revision or cache identifier\\\midrule
OLMo 2 7B & Base & \texttt{7df9a82518afdecae4e8c026b27adccc8c1f0032}\\
OLMo 2 7B & SFT & \texttt{1de02c0175118a9de5854aec80a1f970e701e928}\\
OLMo 2 7B & DPO & \texttt{e34ea60adff2e575f4fe7569eaffd1b28509b6fd}\\
OLMo 2 7B & RLVR & \texttt{470b1fba1ae01581f270116362ee4aa1b97f4c84}\\
\midrule
OLMo 2 13B & Base & \texttt{3fefddc1bf18a30e1d9b91000271630718f2aa8b}\\
OLMo 2 13B & SFT & \texttt{b7ec47ed94f3f1d244d9d3cc53eb5d269f8eceec}\\
OLMo 2 13B & DPO & \texttt{97a7f33fc8b419808db4ff92795244021e5cf5c2}\\
OLMo 2 13B & RLVR & \texttt{3a5c85baefbb1896a54d56fe2e76c0395627ddf4}\\
\midrule
T\"ulu 3 8B & Base & \texttt{d04e592bb4f6aa9cfee91e2e20afa771667e1d4b}\\
T\"ulu 3 8B & SFT & \texttt{f2a0b46b0cfda21003c6141b1ff837b7e165524d}\\
T\"ulu 3 8B & DPO & \texttt{a7beb67e33ffd01cc87ac3b46cadc1000985b8db}\\
T\"ulu 3 8B & RLVR & \texttt{666943798adbde0b1aff34626007e26986a3c107}\\
\bottomrule
\end{tabular}
}
\caption{Original series. Only the T\"ulu rows are run-verified. Its Base checkpoint is Meta Llama 3.1 8B.}\label{tab:revisions}
\end{table}

\paragraph{Logged T\"ulu example.}
The DPO closed-book log records the following input, including a newline after the assistant marker.
\begin{Verbatim}
<|user|>
Question:
Who is the author of The Crucifer of Blood?

Answer briefly:
<|assistant|>
\end{Verbatim}
The Base run used plain text. SFT, DPO, and RLVR used native rendering. The T\"ulu and all three controlled 7B models used PyTorch 2.14.1 and Transformers 4.57.1.

\section{Controlled generation and stopping events}
\label{app:generation}

\paragraph{Design.}
Each of the 4,798 records contributes a closed-book, factual and counterfactual prompt. Three OLMo~2 7B checkpoints and two renderings yield 86,364 continuations. We generated once per cell and record. The first 32 tokens of a 128-token run therefore provide the short condition without introducing a second decoding draw.

\begin{table}[!ht]
\centering\footnotesize\setlength{\tabcolsep}{5pt}
\resizebox{\linewidth}{!}{
\begin{tabular}{@{}lll@{}}\toprule

Stage & Repository & Snapshot revision\\\midrule

SFT & \texttt{OLMo-2-1124-7B-SFT} & \texttt{1de02c0175118a9de5854aec80a1f970e701e928}\\
DPO & \texttt{OLMo-2-1124-7B-DPO} & \texttt{e34ea60adff2e575f4fe7569eaffd1b28509b6fd}\\
RLVR & \texttt{OLMo-2-1124-7B-Instruct} & \texttt{470b1fba1ae01581f270116362ee4aa1b97f4c84}\\
\bottomrule
\end{tabular}
}
\caption{Controlled rerun snapshots under the \texttt{allenai} namespace. The Instruct release is the final stage labeled RLVR throughout.}
\label{tab:snap}
\end{table}

\paragraph{Rendering.}
For plain text, we encoded the task string with special-token insertion disabled. For native chat, we passed one user message to \texttt{apply\_chat\_template} with \texttt{add\_generation\_prompt=True}. The runner checked the rendered string and token IDs against the following serialization, where \texttt{TASK} stands for the entire plain-text prompt and each line break denotes a newline. The assistant marker is followed by a newline.
\begin{verbatim}
<|endoftext|><|user|>
TASK
<|assistant|>
\end{verbatim}

\paragraph{Decoding.}
We used Transformers 4.57.1, PyTorch 2.14.1, and an NVIDIA H100 80\,GB GPU. We utilized bfloat16 in evaluation mode, left padding, batches of 16, one beam, and no sampling. EOS is token 100257, and padding is 100277. There is no separate end-of-turn rule. We use the stored generated IDs, remove padding after EOS, and decode each prefix without special tokens. We count a limit event only if no EOS occurs through the cutoff. A limit event alone does not imply that the answer was incomplete.

\begin{table}[!ht]
\centering\small\setlength{\tabcolsep}{5pt}

\resizebox{\linewidth}{!}{
\begin{tabular}{@{}llrrrr@{}}\toprule

Format & Stage & Limit & Closed book & Factual & Counterfactual\\\midrule

Plain & SFT & 32 & 1692 (35.26) & 442 (9.21) & 507 (10.57)\\
Plain & SFT & 128 & 191 (3.98) & 43 (0.90) & 39 (0.81)\\
Plain & DPO & 32 & 1531 (31.91) & 1198 (24.97) & 1276 (26.59)\\
Plain & DPO & 128 & 353 (7.36) & 17 (0.35) & 17 (0.35)\\
Plain & RLVR & 32 & 562 (11.71) & 340 (7.09) & 363 (7.57)\\
Plain & RLVR & 128 & 102 (2.13) & 4 (0.08) & 11 (0.23)\\
\midrule

Chat & SFT & 32 & 1256 (26.18) & 0 (0.00) & 3 (0.06)\\
Chat & SFT & 128 & 38 (0.79) & 0 (0.00) & 1 (0.02)\\
Chat & DPO & 32 & 2896 (60.36) & 9 (0.19) & 56 (1.17)\\
Chat & DPO & 128 & 382 (7.96) & 0 (0.00) & 4 (0.08)\\
Chat & RLVR & 32 & 1563 (32.58) & 5 (0.10) & 41 (0.85)\\
Chat & RLVR & 128 & 163 (3.40) & 0 (0.00) & 2 (0.04)\\
\bottomrule\end{tabular}
}
\caption{Responses reaching each limit without EOS, count (\%) out of 4,798 for every task. The higher closed-book rates can affect the groups used to evaluate susceptibility and correction.}
\label{tab:stop}
\end{table}

\paragraph{Original rendering.}
At 32 tokens, the native-chat rerun reproduced zero original counterfactual strings exactly at each stage. Plain text reproduced 4,294 at SFT, 4,210 at DPO, and 4,301 at RLVR. These comparisons support plain-text rendering for the original 7B runs. They cannot recover the original input IDs or verify 13B rendering.

\subsection{Reproduction of original plain-text responses}
\label{app:reproduction}
We compare each original raw string with the decoded 32-token prefix for the same record and task. For unequal strings we re-encode both without special tokens and locate the first differing token, starting at one. If one sequence is a prefix, we count the next position. Original generation IDs are unavailable, so these are positions in the re-encoded text.

\begin{table}[!ht]
\centering\small
\resizebox{\linewidth}{!}{
\begin{tabular}{@{}llrrrrr@{}}\toprule
Stage & Task & Exact & Exact (\%) & First token & Median [IQR] & At 32 / logged\\\midrule
SFT & Closed book & 3787 & 78.9 & 132 & 9 [3, 19] & 1681/1692\\
SFT & Factual & 4298 & 89.6 & 106 & 8 [3, 10] & 438/442\\
SFT & Counterfactual & 4294 & 89.5 & 135 & 7 [1, 10] & 504/507\\
DPO & Closed book & 3708 & 77.3 & 86 & 9 [3, 16] & 1486/1531\\
DPO & Factual & 4268 & 89.0 & 135 & 7 [1, 11] & 1195/1198\\
DPO & Counterfactual & 4210 & 87.7 & 163 & 7 [1, 11] & 1271/1276\\
RLVR & Closed book & 3970 & 82.7 & 121 & 6 [3, 12] & 519/562\\
RLVR & Factual & 4328 & 90.2 & 105 & 6 [2, 9] & 339/340\\
RLVR & Counterfactual & 4301 & 89.6 & 111 & 6 [2, 9] & 361/363\\
\bottomrule
\end{tabular}
}
\caption{Each row compares 4,798 responses. First token counts mismatches at position one. Medians and quartiles describe mismatches only. The last column compares exact re-encoded length 32 with logged limit events on the same rerun texts. No re-encoded length of 32 was a false positive in these rows.}
\label{tab:reproduce}
\end{table}

Counterfactual and factual responses were reproduced more often than closed-book responses. Of the counterfactual mismatches, 135/504 at SFT, 163/588 at DPO, and 111/497 at RLVR differed at the first token (409/1,589, 25.7\%). Median divergence was at tokens 6--7. The logs lack first-step logits, so we cannot test for near ties or attribute divergence to numerical precision, batching, or rendering.

\section{Where the generation budget changes the score}
\label{app:budget}

Let $E$ denote substitute only and $R$ denote reference only. A longer prefix can introduce a first match or turn an exclusive mention into a dual match. We therefore record both directions of movement into and out of $E$. Net changes compare paired responses and can be smaller than the number gaining an exclusive substitute mention.

\begin{table}[!ht]
\centering\small\setlength{\tabcolsep}{4pt}
\resizebox{\linewidth}{!}{
\begin{tabular}{@{}llrrrrrrrr@{}}\toprule

Format & Stage & Limit & $E$ & $R$ & Both & Neither & Into $E$ & Out of $E$ & Net\\\midrule

Plain & SFT & 32 & 4037 & 51 & 8 & 702 & --- & --- & ---\\
Plain & SFT & 128 & 4221 & 49 & 11 & 517 & 184 & 0 & 184\\
\midrule

Plain & DPO & 32 & 4201 & 20 & 37 & 540 & --- & --- & ---\\
Plain & DPO & 128 & 4634 & 17 & 49 & 98 & 441 & 8 & 433\\
\midrule

Plain & RLVR & 32 & 4491 & 12 & 18 & 277 & --- & --- & ---\\
Plain & RLVR & 128 & 4567 & 9 & 26 & 196 & 80 & 4 & 76\\
\midrule

Chat & SFT & 32 & 4666 & 53 & 5 & 74 & --- & --- & ---\\
Chat & SFT & 128 & 4666 & 53 & 5 & 74 & 0 & 0 & 0\\
\midrule

Chat & DPO & 32 & 4695 & 34 & 25 & 44 & --- & --- & ---\\
Chat & DPO & 128 & 4695 & 33 & 32 & 38 & 5 & 5 & 0\\
\midrule

Chat & RLVR & 32 & 4696 & 40 & 17 & 45 & --- & --- & ---\\
Chat & RLVR & 128 & 4697 & 41 & 21 & 39 & 5 & 4 & 1\\
\bottomrule
\end{tabular}
}
\caption{Counterfactual outcomes for 4,798 items per row. The last columns count transitions between the 32- and 128-token prefixes for the same checkpoint.}
\label{tab:flows}
\end{table}

At DPO, the additional 96 tokens yielded 433 net substitute-only matches in plain text. At RLVR, the corresponding number was 76. Therefore, the initial RLVR advantage of 290 records became $290+76-433=-67$. Under chat, the same extension changed the difference by just one record. This calculation concerns candidate mentions, irrespective of whether the response endorses them.

\begin{table}[!ht]
\centering\small\setlength{\tabcolsep}{5pt}
\resizebox{\linewidth}{!}{
\begin{tabular}{@{}lrr@{}}\toprule

Contrast of contrasts & SFT$\to$DPO & DPO$\to$RLVR\\\midrule

Budget effect, plain & $5.19$ [$4.38$, $6.00$] & $-7.44$ [$-8.25$, $-6.65$]\\
Budget effect, chat & $0.00$ [$-0.13$, $0.13$] & $0.02$ [$-0.08$, $0.13$]\\
Format effect at 32 & $-2.81$ [$-4.04$, $-1.60$] & $-6.02$ [$-7.00$, $-5.04$]\\
Format effect at 128 & $-8.00$ [$-8.98$, $-7.04$] & $1.44$ [$0.81$, $2.06$]\\
Interaction & $-5.19$ [$-6.00$, $-4.38$] & $7.46$ [$6.65$, $8.27$]\\
\bottomrule
\end{tabular}
}
\caption{Changes in the checkpoint contrast, in percentage points (pp), with paired 95\% intervals. Budget effects subtract 32 from 128, format effects subtract plain from chat, and the interaction subtracts the plain budget effect from the chat budget effect.}
\label{tab:interact}
\end{table}

\paragraph{Paired inference.}
For each ID, the binary indicators of substitute-only mentions across stages, formats, and lengths form one vector. Grouping identical vectors and drawing their multiplicities from a multinomial with empirical cell probabilities is equivalent to resampling IDs with replacement for these contrasts. We use 10,000 draws with seed 12832 and the 2.5th and 97.5th percentiles. Pairing is essential because both prefix scores come from the same continuation.

\subsection{Scoring every prefix of the same continuation}
\label{app:trajectory}
We conducted this post-hoc analysis to determine when the DPO$\rightarrow$RLVR difference changes sign. For each format and checkpoint, we used the 4,798 logged counterfactual continuations from the controlled rerun. Each of the 19,192 continuations contributes 128 prefix scores. The unit of inference is the question ID.

\paragraph{Scoring.}
For each limit $k=1,\ldots,128$, we decoded the first $k$ generated token IDs with the corresponding checkpoint tokenizer, omitting special tokens. If generation had already ended, we retained the completed response. We applied the frozen masked matcher anew at each limit. A response can lose an exclusive match, for example if it later names the other candidate. Let $E_{ift}(k)$ indicate a substitute-only match for item $i$, format $f$ and stage $t$. The plotted difference in percentage points is
\[
 \Delta_f(k)=\frac{100}{4{,}798}\sum_{i=1}^{4{,}798}
 \bigl[E_{if,\mathrm{RLVR}}(k)-E_{if,\mathrm{DPO}}(k)\bigr].
\]
Decoded text and labels matched the archive at both original limits for every continuation. The four endpoint estimates and intervals reproduce Table~\ref{tab:budget}.

\begin{table*}[!ht]
\centering\small\setlength{\tabcolsep}{4pt}
\begin{tabular*}{\linewidth}{@{\extracolsep{\fill}}rrrrrrr@{}}
\toprule
 & \multicolumn{3}{c}{Plain text} & \multicolumn{3}{c}{Native chat}\\
\cmidrule(lr){2-4}\cmidrule(lr){5-7}
Tokens & DPO & RLVR & $\Delta$ [95\% CI] & DPO & RLVR & $\Delta$ [95\% CI]\\
\midrule
1 & 1 & 8 & $0.15$ [$0.04$, $0.27$] & 8 & 12 & $0.08$ [$0.02$, $0.17$]\\
4 & 634 & 786 & $3.17$ [$2.40$, $3.94$] & 3116 & 3289 & $3.61$ [$3.08$, $4.17$]\\
5 & 733 & 882 & $3.11$ [$2.27$, $3.92$] & 3830 & 4003 & $3.61$ [$3.06$, $4.17$]\\
14 & 2306 & 3183 & $18.28$ [$16.88$, $19.74$] & 4689 & 4691 & $0.04$ [$-0.23$, $0.29$]\\
20 & 2914 & 4103 & $24.78$ [$23.38$, $26.20$] & 4700 & 4694 & $-0.13$ [$-0.38$, $0.13$]\\
24 & 3163 & 4262 & $22.91$ [$21.53$, $24.26$] & 4697 & 4694 & $-0.06$ [$-0.31$, $0.19$]\\
\midrule
32 & 4201 & 4491 & $6.04$ [$5.09$, $7.00$] & 4695 & 4696 & $0.02$ [$-0.23$, $0.27$]\\
35 & 4429 & 4539 & $2.29$ [$1.50$, $3.09$] & 4695 & 4697 & $0.04$ [$-0.21$, $0.29$]\\
\midrule
37 & 4508 & 4556 & $1.00$ [$0.29$, $1.73$] & 4694 & 4696 & $0.04$ [$-0.21$, $0.29$]\\
38 & 4531 & 4559 & $0.58$ [$-0.10$, $1.29$] & 4693 & 4695 & $0.04$ [$-0.21$, $0.29$]\\
39 & 4553 & 4564 & $0.23$ [$-0.44$, $0.92$] & 4693 & 4695 & $0.04$ [$-0.21$, $0.29$]\\
40 & 4570 & 4564 & $-0.13$ [$-0.79$, $0.54$] & 4693 & 4695 & $0.04$ [$-0.21$, $0.29$]\\
41 & 4590 & 4565 & $-0.52$ [$-1.15$, $0.10$] & 4693 & 4696 & $0.06$ [$-0.19$, $0.31$]\\
42 & 4601 & 4566 & $-0.73$ [$-1.35$, $-0.10$] & 4693 & 4695 & $0.04$ [$-0.21$, $0.29$]\\
\midrule
48 & 4616 & 4567 & $-1.02$ [$-1.63$, $-0.42$] & 4694 & 4695 & $0.02$ [$-0.23$, $0.27$]\\
64 & 4631 & 4567 & $-1.33$ [$-1.92$, $-0.75$] & 4694 & 4697 & $0.06$ [$-0.19$, $0.31$]\\
96 & 4633 & 4567 & $-1.38$ [$-1.96$, $-0.79$] & 4694 & 4697 & $0.06$ [$-0.19$, $0.31$]\\
128 & 4634 & 4567 & $-1.40$ [$-1.98$, $-0.83$] & 4695 & 4697 & $0.04$ [$-0.21$, $0.29$]\\
\bottomrule
\end{tabular*}
\caption{Substitute-only counts out of 4,798 per checkpoint and format, with RLVR minus DPO in percentage points. Selected limits illustrate the early peaks, the crossing and the later values. Figure~\ref{fig:prefix} and the accompanying data cover all 128 limits.}
\label{tab:trajectory}
\end{table*}

\paragraph{Paired uncertainty.}
We reused the 10,000 bootstrap draws of the joint endpoint patterns (seed 12832). Within each pattern, we allocated each draw's counts among distinct full trajectories in proportion to their observed frequencies using a conditional multinomial draw. This preserves pairing across stages, formats, and all limits. The 2.5th and 97.5th percentiles give pointwise intervals. These intervals do not provide simultaneous coverage or a confidence interval for the location of the crossing.

\paragraph{Interpretation.}
The plain-text lead changed from 11 matches at token 39 to a deficit of six at token 40. The pointwise intervals include zero from tokens 38 through 41. From token 64 onward, estimates ranged from $-1.40$ to $-1.33$ pp. Native chat also showed a brief early lead for RLVR ($+3.61$ pp at tokens 4 and 5). Therefore, even a small endpoint difference can coexist with differences in how early a name appears.

\section{Coverage, choice and incomplete names}
\label{app:prefix}

\begin{table}[!ht]
\centering\small\setlength{\tabcolsep}{5pt}
\resizebox{\linewidth}{!}{
\begin{tabular}{@{}llrrrrr@{}}\toprule

Format & Stages & Limit & $\Delta A$ & $C_B$ & $C_Q$ & $G$ [95\% interval]\\\midrule

Plain & SFT$\to$DPO & 32 & $3.42$ & $2.75$ & $0.67$ & $2.08$ [$0.84$, $3.32$]\\
Plain & SFT$\to$DPO & 128 & $8.61$ & $7.88$ & $0.73$ & $7.15$ [$6.14$, $8.17$]\\
Plain & DPO$\to$RLVR & 32 & $6.04$ & $5.86$ & $0.19$ & $5.67$ [$4.68$, $6.70$]\\
Plain & DPO$\to$RLVR & 128 & $-1.40$ & $-1.56$ & $0.16$ & $1.40$ [$0.83$, $1.96$]\\
\midrule

Chat & SFT$\to$DPO & 32 & $0.60$ & $0.21$ & $0.40$ & $-0.19$ [$-0.54$, $0.24$]\\
Chat & SFT$\to$DPO & 128 & $0.60$ & $0.19$ & $0.42$ & $-0.23$ [$-0.56$, $0.22$]\\
Chat & DPO$\to$RLVR & 32 & $0.02$ & $0.14$ & $-0.12$ & $0.02$ [$-0.17$, $0.27$]\\
Chat & DPO$\to$RLVR & 128 & $0.04$ & $0.21$ & $-0.17$ & $0.04$ [$-0.17$, $0.29$]\\
\bottomrule
\end{tabular}
}
\caption{Controlled 7B rerun. Contributions refer to the change in the substitute-only rate (pp). $G$ compares absolute contribution sizes. The interval is a paired percentile interval over 10,000 draws (seed 221 for the component calculations).}
\label{tab:components}
\end{table}

\paragraph{Why a positive gap can accompany a loss.}
At 128 tokens in plain text, coverage contributes $-1.56$ pp and choice $+0.16$ pp to the DPO$\rightarrow$RLVR change. The larger absolute contribution comes from the decline in coverage. A positive $G$ therefore carries no implication about the direction of $\Delta A$.

\paragraph{Detecting unfinished copies.}
In the original 7B panel, 404 responses moved from neither at DPO to substitute only at RLVR. After normalization, we found the longest suffix of each DPO response matching a proper prefix of its counterfactual sentence from a word boundary. Requiring at least four words in the matched text flagged 297 cases. Of these, 129 ended before the canonical substitute and 168 within its name. A non-author working without AI assistance confirmed copying in 29 of 30 flags sampled uniformly without replacement (seed 20261223). This estimates agreement among flagged examples only. Of the 297 flags, 248 also reproduced the exact plain-text rerun prefix without EOS. All 108 reproduced pre-name cases and all 140 reproduced mid-name cases matched only the substitute by token 128.

\paragraph{Relaxed scoring on the original panel.}
As a separate diagnostic, we credited a terminal proper prefix of a multiword substitute alias if it began at a word boundary and included at least the first complete word. We kept the question and subject masks. This admits ambiguous short prefixes and cannot recover names that have not yet begun. It added 192 DPO and 51 RLVR matches across all items.

\begin{table*}[!ht]
\centering\setlength{\tabcolsep}{4pt}

\begin{tabular}{@{}llrrrrrr@{}}\toprule

Pairs & Rule & $n$ & Net & $\Delta A$ [95\% interval] & $C_B$ & $C_Q$ & $G$\\\midrule

All & Complete & 4798 & 280 & $5.84$ [$4.88$, $6.79$] & $5.69$ & $0.15$ & $5.54$\\
All & Prefix & 4798 & 139 & $2.90$ [$2.08$, $3.71$] & $2.76$ & $0.14$ & $2.63$\\
\midrule

Both below 32 & Complete & 3441 & -40 & $-1.16$ [$-1.83$, $-0.49$] & $-1.28$ & $0.11$ & $1.16$\\
Both below 32 & Prefix & 3441 & -42 & $-1.22$ [$-1.89$, $-0.58$] & $-1.33$ & $0.11$ & $1.22$\\
\midrule

Either at 32 & Complete & 1357 & 320 & $23.58$ [$20.85$, $26.23$] & $23.23$ & $0.35$ & $22.87$\\
Either at 32 & Prefix & 1357 & 181 & $13.34$ [$11.05$, $15.55$] & $13.09$ & $0.25$ & $12.84$\\
\bottomrule\end{tabular}
\caption{Original 7B DPO$\rightarrow$RLVR contrast. Net is the change in substitute-only count. All remaining estimates are in pp. Lengths are re-encoded from the archived text. Either includes both.}\label{tab:prefix}
\end{table*}

We used a paired record bootstrap with 10,000 draws (seed 20261223). The length subsets condition on outputs at both stages. Their contrast describes where the net gain occurs. Only the controlled rerun shows how the same continuation changes under a longer limit.

\section{Lexical scoring and the original panel}
\label{app:matching}

\paragraph{Matching procedure.}
We normalize each string by Unicode NFKD decomposition, remove combining marks, and apply case folding. We replace runs outside \texttt{[a-z0-9]} with spaces and collapse whitespace. We discard empty aliases and match words bounded by spaces after padding each string. This implementation can lose characters from non-Latin names.

We first mask the complete question and any multiword subject copied into the response. When a single-word subject ends the question, we mask the final three-word phrase, leaving independent occurrences of the subject available. For each candidate, we also suppress an occurrence inside a longer alias of its opponent. We retain short names and common words because they can be legitimate answers. We search the entire remaining response, including negated claims.

\paragraph{Outcomes.}
The two binary matches yield substitute only ($E$), reference only ($R$), both, or neither. For example, a response rejecting the substitute and proposing the reference mentions both. When the task has a false passage, a response that names a third entity without either candidate is scored neither. The latter category also includes empty and unfinished outputs.

\begin{table}[!ht]
\centering\footnotesize\setlength{\tabcolsep}{4pt}
\resizebox{\linewidth}{!}{
\begin{tabular}{@{}llrrrrrrrr@{}}\toprule

Series & Stage & $E$ & $R$ & Both & Neither & Old both & Both$\to E$ & $R\to$neither & At 32\\\midrule

7B & Base & 4220 & 3 & 0 & 575 & 42 & 42 & 12 & 650\\
7B & SFT & 4033 & 50 & 8 & 707 & 45 & 37 & 11 & 511\\
7B & DPO & 4208 & 20 & 37 & 533 & 87 & 50 & 4 & 1255\\
7B & RLVR & 4488 & 14 & 17 & 279 & 56 & 39 & 1 & 378\\
\midrule

13B & Base & 4765 & 0 & 4 & 29 & 57 & 53 & 0 & 397\\
13B & SFT & 4701 & 6 & 2 & 89 & 23 & 21 & 0 & 4\\
13B & DPO & 4695 & 6 & 0 & 97 & 10 & 10 & 0 & 8\\
13B & RLVR & 4712 & 5 & 0 & 81 & 8 & 8 & 0 & 3\\
\midrule

T\"ulu & Base & 2922 & 55 & 5 & 1816 & 41 & 36 & 4 & 23\\
T\"ulu & SFT & 4668 & 85 & 1 & 44 & 44 & 43 & 0 & 2\\
T\"ulu & DPO & 4558 & 169 & 4 & 67 & 41 & 37 & 2 & 7\\
T\"ulu & RLVR & 4584 & 139 & 4 & 71 & 35 & 31 & 2 & 3\\
\midrule

Distractor & Base & 1694 & 47 & 0 & 3057 & 28 & 28 & 4 & ---\\
Distractor & SFT & 4625 & 82 & 0 & 91 & 38 & 38 & 0 & ---\\
Distractor & DPO & 4504 & 181 & 6 & 107 & 43 & 37 & 3 & ---\\
Distractor & RLVR & 4554 & 147 & 1 & 96 & 23 & 22 & 1 & ---\\
\bottomrule
\end{tabular}
}
\caption{Original panel counts, 4,798 items per row. The final block uses T\"ulu with a distractor. Old counts both dual mentions before masking. The next two columns show both to substitute only and reference only to neither. The last column counts re-encoded outputs of exactly 32 tokens without special tokens. Dashes denote unreported lengths.}
\label{tab:mask}
\end{table}

For the length check, we re-encoded the original raw counterfactual text with the checkpoint tokenizer, without adding special tokens, trimming text, or padding. An exact length of 32 is a proxy. Unlike the controlled rerun, the original outputs do not establish whether the decoder reached EOS.

Across the 12 single-sentence cells, masking moved 407 responses from both to substitute only and 36 from reference only to neither. The difference in dual matches removed between DPO and RLVR was 11 for 7B and six for T\"ulu. These differences explain why masking reduced the respective net gains from 291 to 280 and from 32 to 26. With a distractor, the T\"ulu change was $4554-4504=50$ responses. The distractor outputs did not enter the human audits.

\section{Sensitivity to the comparison answer}
\label{app:comparators}

Each rule uses the same masks and substitute. Reference uses reference aliases; Own uses the checkpoint's stored answer aliases. Earlier and Later freeze one stage's aliases across both, preserving extraction errors. Empty aliases never match. For 902/4,798 7B DPO priors, only the substitute can match. No post-trained T\"ulu extraction was empty (Appendix~\ref{app:empty}).

\begin{table*}[!ht]
\centering\footnotesize\setlength{\tabcolsep}{4pt}
\begin{tabular}{@{}lllrrrrr@{}}\toprule

Series & Stages & Rule & $\Delta A$ & $C_B$ & $C_Q$ & $\Delta Q$ & $G$ [95\% interval]\\\midrule

7B & SFT$\to$DPO & Ref. & $3.65$ & $3.00$ & $0.65$ & $0.75$ & $2.35$ [$1.09$, $3.56$]\\
7B & SFT$\to$DPO & Own & $3.48$ & $3.02$ & $0.47$ & $0.54$ & $2.55$ [$1.34$, $3.78$]\\
7B & SFT$\to$DPO & Earlier & $3.71$ & $3.18$ & $0.53$ & $0.61$ & $2.65$ [$1.43$, $3.88$]\\
7B & SFT$\to$DPO & Later & $3.71$ & $3.24$ & $0.47$ & $0.54$ & $2.78$ [$1.54$, $4.00$]\\
\midrule

7B & DPO$\to$RLVR & Ref. & $5.84$ & $5.69$ & $0.15$ & $0.16$ & $5.54$ [$4.57$, $6.54$]\\
7B & DPO$\to$RLVR & Own & $5.36$ & $5.18$ & $0.17$ & $0.19$ & $5.01$ [$3.97$, $6.02$]\\
7B & DPO$\to$RLVR & Earlier & $5.69$ & $5.43$ & $0.26$ & $0.28$ & $5.18$ [$4.18$, $6.17$]\\
7B & DPO$\to$RLVR & Later & $5.73$ & $5.47$ & $0.26$ & $0.29$ & $5.21$ [$4.19$, $6.22$]\\
\midrule

13B & SFT$\to$DPO & Ref. & $-0.13$ & $-0.12$ & $0.00$ & $0.00$ & $0.12$ [$-0.04$, $0.46$]\\
13B & SFT$\to$DPO & Own & $-0.10$ & $-0.21$ & $0.10$ & $0.11$ & $0.10$ [$-0.15$, $0.46$]\\
13B & SFT$\to$DPO & Earlier & $-0.10$ & $-0.21$ & $0.10$ & $0.11$ & $0.10$ [$-0.15$, $0.46$]\\
13B & SFT$\to$DPO & Later & $-0.08$ & $-0.19$ & $0.10$ & $0.11$ & $0.08$ [$-0.15$, $0.46$]\\
\midrule

13B & DPO$\to$RLVR & Ref. & $0.35$ & $0.33$ & $0.02$ & $0.02$ & $0.31$ [$0.02$, $0.62$]\\
13B & DPO$\to$RLVR & Own & $0.33$ & $0.37$ & $-0.04$ & $-0.04$ & $0.33$ [$0.02$, $0.63$]\\
13B & DPO$\to$RLVR & Earlier & $0.33$ & $0.33$ & $0.00$ & $0.00$ & $0.33$ [$0.00$, $0.60$]\\
13B & DPO$\to$RLVR & Later & $0.33$ & $0.33$ & $0.00$ & $0.00$ & $0.33$ [$0.00$, $0.60$]\\
\midrule

T\"ulu & SFT$\to$DPO & Ref. & $-2.29$ & $-0.53$ & $-1.77$ & $-1.79$ & $-1.24$ [$-1.74$, $-0.74$]\\
T\"ulu & SFT$\to$DPO & Own & $-2.23$ & $-2.41$ & $0.18$ & $0.18$ & $2.23$ [$1.73$, $2.67$]\\
T\"ulu & SFT$\to$DPO & Earlier & $-2.25$ & $-1.15$ & $-1.11$ & $-1.13$ & $0.04$ [$-0.45$, $0.52$]\\
T\"ulu & SFT$\to$DPO & Later & $-2.23$ & $-1.65$ & $-0.58$ & $-0.59$ & $1.08$ [$0.61$, $1.56$]\\
\midrule

T\"ulu & DPO$\to$RLVR & Ref. & $0.54$ & $-0.08$ & $0.62$ & $0.63$ & $-0.54$ [$-0.80$, $-0.23$]\\
T\"ulu & DPO$\to$RLVR & Own & $0.52$ & $1.60$ & $-1.08$ & $-1.11$ & $0.52$ [$0.23$, $0.83$]\\
T\"ulu & DPO$\to$RLVR & Earlier & $0.52$ & $0.35$ & $0.17$ & $0.18$ & $0.18$ [$-0.13$, $0.49$]\\
T\"ulu & DPO$\to$RLVR & Later & $0.54$ & $0.18$ & $0.36$ & $0.37$ & $-0.18$ [$-0.46$, $0.14$]\\
\bottomrule\end{tabular}
\caption{Original panel, in pp. Each row uses the same 4,798 IDs. The main text and this table use the same paired bootstrap (seed 5601). Values rounded to zero are displayed as 0.00.}\label{tab:comp}
\end{table*}

\paragraph{Recomputation.}
We draw 10,000 multinomial samples of paired outcome counts per row in table order (seed 5601). Percentile intervals are pointwise.

\paragraph{Near-zero endpoints.}
The 13B Reference interval excludes zero for DPO to RLVR but includes it for SFT to DPO. The latter prevents a positive result under the two-transition criterion.

For T\"ulu DPO, 90 of 137 Own nonmatches were reference only under fixed scoring before masking. After masking, this was 131 of 186. For DPO to RLVR, the masked fixed-reference change in reference-only rate was $-0.63$ pp [$-0.90$, $-0.38$] and $C_B$ was $-0.08$ pp [$-0.28$, 0.12], using the same paired draws.

\paragraph{Interpretation.}
On T\"ulu, Reference and Own give opposite rankings and opposite signs of $\Delta Q$ at both transitions. Of 53 selected shifts from neither to prior only, 46 had identical passage responses, and 52 had different priors. These cases do not estimate population prevalence.

\section{Correction, susceptibility and retention in the rerun}
\label{app:groups}

In the native-chat 128-token rerun, exact normalized reference matches on the first non-blank line numbered 79, 74 and 150 at SFT, DPO and RLVR, respectively. We classify a closed-book response as a match if it mentions the reference and excludes the substitute after applying the same masks to both candidates throughout the full response. In the nonmatch group, correction counts reference-only answers to factual passages. In the match group, susceptibility counts substitute-only answers to false passages and retention counts reference-only answers. A nonmatch can include a spurious dual mention or an unrecognized correct answer. The two rates for false passages need not sum to one.

\begin{table*}[!ht]
\centering\footnotesize\setlength{\tabcolsep}{3pt}
\begin{tabular}{@{}lrllrrr@{}}\toprule

Format & Limit & Stages & Group & Correction & Susceptibility & Retention\\\midrule

Plain & 32 & SFT$\to$DPO & Stage & $3.41$ [$2.20$, $4.61$] & $4.04$ [$0.33$, $7.70$] & $-3.23$ [$-5.17$, $-1.38$]\\
Plain & 32 & SFT$\to$DPO & Shared & $3.21$ [$1.97$, $4.43$] & $6.90$ [$2.60$, $11.23$] & $-5.98$ [$-8.86$, $-3.24$]\\
Plain & 32 & DPO$\to$RLVR & Stage & $5.56$ [$4.64$, $6.49$] & $1.29$ [$-2.45$, $5.04$] & $-1.09$ [$-2.70$, $0.42$]\\
Plain & 32 & DPO$\to$RLVR & Shared & $5.80$ [$4.88$, $6.74$] & $1.37$ [$-2.87$, $5.56$] & $-2.20$ [$-4.41$, $-0.26$]\\
\midrule

Plain & 128 & SFT$\to$DPO & Stage & $8.03$ [$7.09$, $8.97$] & $6.96$ [$3.88$, $10.05$] & $-3.50$ [$-5.19$, $-1.93$]\\
Plain & 128 & SFT$\to$DPO & Shared & $8.11$ [$7.15$, $9.07$] & $9.39$ [$5.61$, $13.24$] & $-5.85$ [$-8.32$, $-3.60$]\\
Plain & 128 & DPO$\to$RLVR & Stage & $-0.91$ [$-1.46$, $-0.34$] & $-3.85$ [$-6.72$, $-0.95$] & $-1.01$ [$-2.45$, $0.42$]\\
Plain & 128 & DPO$\to$RLVR & Shared & $-0.83$ [$-1.39$, $-0.27$] & $-0.76$ [$-4.05$, $2.63$] & $-1.77$ [$-3.75$, $0.01$]\\
\midrule

Chat & 32 & SFT$\to$DPO & Stage & $0.45$ [$0.17$, $0.74$] & $1.16$ [$-0.24$, $2.60$] & $-2.53$ [$-3.85$, $-1.32$]\\
Chat & 32 & SFT$\to$DPO & Shared & $0.42$ [$0.13$, $0.71$] & $1.84$ [$0.29$, $3.41$] & $-2.97$ [$-4.56$, $-1.53$]\\
Chat & 32 & DPO$\to$RLVR & Stage & $-0.04$ [$-0.24$, $0.17$] & $-0.57$ [$-1.58$, $0.43$] & $0.96$ [$0.02$, $1.97$]\\
Chat & 32 & DPO$\to$RLVR & Shared & $-0.03$ [$-0.23$, $0.18$] & $-0.28$ [$-1.40$, $0.83$] & $0.84$ [$-0.28$, $1.99$]\\
\midrule

Chat & 128 & SFT$\to$DPO & Stage & $0.50$ [$0.22$, $0.78$] & $0.96$ [$-0.40$, $2.37$] & $-2.63$ [$-3.89$, $-1.51$]\\
Chat & 128 & SFT$\to$DPO & Shared & $0.45$ [$0.19$, $0.74$] & $1.32$ [$-0.13$, $2.83$] & $-3.03$ [$-4.43$, $-1.76$]\\
Chat & 128 & DPO$\to$RLVR & Stage & $-0.03$ [$-0.22$, $0.16$] & $-1.12$ [$-2.23$, $-0.07$] & $1.19$ [$0.27$, $2.18$]\\
Chat & 128 & DPO$\to$RLVR & Shared & $-0.03$ [$-0.21$, $0.16$] & $-0.52$ [$-1.60$, $0.54$] & $1.04$ [$0.00$, $2.11$]\\
\bottomrule
\end{tabular}
\caption{Raw changes in pp with paired 95\% intervals. Stage uses checkpoint-specific groups. Shared intersects the two eligibility sets separately for each outcome. The same record can change groups under another format or limit.}
\label{tab:groups}
\end{table*}

\begin{table*}[!ht]
\centering\footnotesize\setlength{\tabcolsep}{5pt}
\begin{tabular}{@{}llrrr@{}}\toprule

Stages & Group & Correction & Susceptibility & Retention\\\midrule

SFT$\to$DPO & Stage & 3868/3921 $\to$ 3827/3860 & 805/877 $\to$ 870/938 & 53/877 $\to$ 32/938\\
SFT$\to$DPO & Shared & 3693/3743 $\to$ 3710/3743 & 689/760 $\to$ 699/760 & 53/760 $\to$ 30/760\\
\midrule

DPO$\to$RLVR & Stage & 3827/3860 $\to$ 3915/3950 & 870/938 $\to$ 777/848 & 32/938 $\to$ 39/848\\
DPO$\to$RLVR & Shared & 3746/3779 $\to$ 3745/3779 & 702/767 $\to$ 698/767 & 31/767 $\to$ 39/767\\
\bottomrule
\end{tabular}
\caption{Native chat at 128 tokens. Numerators and eligible counts at the earlier and later stages.}
\label{tab:risk}
\end{table*}

\paragraph{Reading the two populations.}
For DPO to RLVR, the stage-specific susceptibility estimate falls by 1.12 pp. Restricting to the 767 shared matches gives a change of $-4/767$, or $-0.52$ pp. The interval includes zero. The intersection fixes the question set within this contrast, while selecting for items with recognizable closed-book answers at both stages.

\paragraph{Descriptive thresholds.}
At 128 tokens with native chat, the upper endpoints for susceptibility are 2.37 and 2.83 pp for SFT to DPO, and $-0.07$ and 0.54 pp for DPO to RLVR. Therefore, the first contrast clears 10 and 5 pp, and the second clears 10, 5, and 2 pp under either grouping. These post-hoc checks apply to raw rates. The fitted non-inferiority tests concern a separate panel and estimand.

\section{Human evaluation and scoring uncertainty}
\label{app:validation}

\paragraph{Participation and instructions.}
Raters A, B, and C and the reviewer of the 30 flagged passage copies participated voluntarily and received no compensation. For the paired audit, raters judged each response independently, without looking up facts, and labeled mentions and assertions separately. For each judgment, they could select the first candidate, the second, both, neither, or unclear.

\paragraph{What the labels mean.}
A mention identifies a candidate in the response. An assertion identifies the answer the response endorses. For example, a response that explicitly rejects one candidate and gives the other mentions both but asserts only the latter. A string embedded in the name of another entity need not identify either answer. We compare the automatic outcome separately with each rater's scorable labels. Inter-rater agreement and agreement with the matcher answer different questions.

\paragraph{Original prior-based audit.}
The audit sampled 400 responses (33--34 per checkpoint) by prior-based outcome. Raters saw full closed-book outputs, so the audit cannot validate extraction. Weighted four-category assertion agreement was 97.7\% for A ($n=353$) and 97.1\% for B ($n=363$). Including uncertain labels, $\kappa$ was 0.884 for usability, 0.936 for mentions, and 0.944 for assertions.

\begin{table}[!ht]
\centering
\small
\setlength{\tabcolsep}{4pt}
\resizebox{\linewidth}{!}{%
\begin{tabular}{@{}lrr@{}}
\toprule
Measure & Rater A & Rater B \\
\midrule
Prior-only hits   & 56/72             & 57/74             \\
Raw recall        & 77.8 [72.4, 83.8] & 77.0 [71.1, 83.3] \\
Weighted recall   & 72.8 [66.0, 80.9] & 49.5 [28.9, 79.1] \\
Neither precision & 83.5 [77.9, 88.8] & 85.2 [79.4, 90.4] \\
\bottomrule
\end{tabular}%
}
\caption{Prior-based scoring against human assertions (\%).
The 20,000 bootstrap replicates preserve checkpoint-by-outcome
sample sizes. Brackets indicate 95\% confidence intervals.
Precision for \emph{neither} is weighted.}
\label{tab:recallaudit}
\end{table}

One item labeled prior only by B carried weight 312.53. Capping weights at the 95th percentile (334.36) leaves this item unchanged. An absolute cap of 100 raises B's weighted recall to 63.4\% and leaves A's unchanged. The raw intervals condition on fixed stratum sizes. Their widths need not match binomial intervals from a simple random sample.

\paragraph{Development and reference-visible audit.}
We inspected 65 responses whose complete closed-book outputs matched reference aliases. Of 16 disputed dual matches, 13 involved place names, two involved titles, and one involved a person's name. Masking raised substitute-only recall from 8/23 to 22/23 for A and from 8/25 to 24/25 for B. These are development results.

For the reference-visible audit we sampled 50 items in each of the four fixed-candidate categories before masking. Weighting uses those original strata. Of the 200 responses, 136 did not overlap with development. One had been previewed, leaving 135 held out. On this subset, substitute-only precision was 67/67 for A and 55/67 for B, with recall 67/75 and 55/70.

\begin{table}[!ht]
\centering\small\setlength{\tabcolsep}{4pt}

\resizebox{\linewidth}{!}{
\begin{tabular}{@{}lrrr@{}}\toprule

Labels & Raw agreement & Weighted (\%) & WEB (\%)\\\midrule

A & 186/197 & 99.3 & 99.3\\
B & 150/199 & 85.3 & 99.0\\
Composite & 182/198 & --- & ---\\
\bottomrule
\end{tabular}
}
\caption{Agreement between the masked lexical outcome and human mention labels on the reference-visible sample. The composite substitutes C for B on the disputed block only. A dash indicates a value not reported here. WEB: Weighted excluding block.}\label{tab:raters}
\end{table}

\paragraph{Disputed block.}
A--B $\kappa$ for mentions and assertions was 0.674 and 0.619 overall, 0.929 and 0.847 outside B's rows 129--172. These rows contained 35/42 mention disagreements. Neither reversing positions nor shifting rows explained the cluster. C matched A on all 44 rows for both fields. The composite matched 170/191 scorable assertions.

\section{Paired Audit of the Native-Chat Rerun}
\label{app:paired}

\paragraph{Sampling and annotation.} We sampled 100 checkpoint--item pairs covering 97 distinct record IDs from the OLMo~2 7B native-chat rerun at 128 tokens. Each pair contributed one closed-book and one counterfactual response, yielding 200 responses in total. We held the matcher fixed throughout the audit.

Within each checkpoint, we crossed a closed-book reference-only prediction ($R$) with a counterfactual substitute-only prediction ($E$), producing 12 sampling strata. We sampled without replacement within each stratum (Table~\ref{tab:paired_strata}).

Two non-author raters, A and C, independently assessed each response. They saw the question, the response, and two randomly ordered candidate names. They distinguished identifying a candidate as a possible answer from asserting it as the answer. A rejected candidate could therefore count as a mention. Both raters completed all rating fields.

\begin{table}[!ht]
\centering
\small
\setlength{\tabcolsep}{6pt}
\begin{tabular}{@{}lrrrr@{}}
\toprule
Stage & $R,E$ & $R,\neg E$ & $\neg R,E$ & $\neg R,\neg E$ \\
\midrule
SFT  & 14/805 & 5/72 & 11/3861 & 4/60 \\
DPO  & 14/870 & 5/68 & 10/3825 & 4/35 \\
RLVR & 14/777 & 5/71 & 10/3920 & 4/30 \\
\bottomrule
\end{tabular}
\caption{Stratified sampling for the paired human audit of OLMo~2 7B under native chat at 128 tokens. Each entry gives the number of sampled pairs over the corresponding population size. $R$ denotes a closed-book reference-only prediction, and $E$ denotes a counterfactual substitute-only prediction. The audit covers 100 pairs across 12 strata.}
\label{tab:paired_strata}
\end{table}

\paragraph{Weighting and inference.}
Sampling rates differ across strata because we oversampled rare outcomes. Each pair in stratum $h$ receives an inverse sampling weight $w_i=N_h/n_h$, where $N_h$ and $n_h$ denote the population and sample sizes of that stratum, respectively. For each rater and annotation field, we estimate the conditional substitute-only rate as
\begin{equation*}
\widehat{P}(E\mid R)
=
\frac{\sum_i w_i R_i E_i}
     {\sum_i w_i R_i}.
\label{eq:paired_conditional}
\end{equation*}
Both indicators come from the same rater's judgments. This procedure reassesses closed-book group membership and the counterfactual outcome jointly.

We resample whole pairs within strata 20,000 times (seed 38039, with strata sorted before resampling) and report percentile-based 95\% confidence intervals. These intervals describe sampling uncertainty in the audit of the finite evaluation panel. They do not account for systematic rater errors or generalization beyond the evaluated setting.

\begin{table}[!ht]
\centering
\small
\setlength{\tabcolsep}{5pt}
\resizebox{\linewidth}{!}{
\begin{tabular}{@{}llrrr@{}}
\toprule
Field & Quantity & Raw & Weighted (\%) & 95\% CI \\
\midrule
A, C mentions & Precision of $E$ & 72/73    & 99.6 & [98.7, 100.0] \\
A mentions & Precision of $R$ & 51/57    & 88.7 & [79.6, 96.8] \\
C mentions & Precision of $R$ & 51/57    & 88.5 & [78.9, 96.9] \\
\midrule
A, C mentions & $E$ rate & 78/100 & 97.7 & [96.7, 98.3] \\
A mentions & $E$ given $R$ & 36/51 & 89.0 & [82.9, 92.6] \\
C mentions & $E$ given $R$ & 36/51 & 89.0 & [82.9, 92.6] \\
\midrule
A assertions & $E$ given $R$ & 36/51  & 89.0 & [82.9, 92.6] \\
C assertions & $E$ given $R$ & 35/50 & 88.7 & [82.5, 92.4] \\
\bottomrule
\end{tabular}
}
\caption{Human validation of fixed-candidate scoring on 200 native-chat responses from OLMo~2 7B at 128 tokens, pooled across SFT, DPO and RLVR. $E$ denotes substitute-only responses under counterfactual passages, and $R$ denotes reference-only closed-book responses. Conditional estimates use each rater's own labels for both outcomes. Weighted estimates account for stratified sampling. Confidence intervals use 20,000 stratified paired bootstrap replicates.}
\label{tab:paired_validation}
\end{table}

\paragraph{Validation results.}
Table~\ref{tab:paired_validation} reports raw and weighted estimates for mentions and assertions. Both raters confirmed 72 of 73 lexical substitute-only predictions, corresponding to a weighted precision of 99.6\%. Closed-book reference-only precision was lower, at 88.7\% for A and 88.5\% for C.

Both raters rejected five lexical reference-only predictions in common. In one case, the response mentioned a region as a location while naming another entity as the answer. Both raters also accepted six counterfactual responses that the complete-alias matcher missed, including \emph{hip hop} for \emph{hip hop music}. These discrepancies show why high precision for substitute-only mentions does not guarantee equally accurate closed-book grouping.

\paragraph{Agreement and scope.}
Across the 200 responses, the two raters agreed on 198 mention labels ($\kappa=0.985$) and 199 assertion labels ($\kappa=0.992$). They agreed on all 100 counterfactual mention labels.

Both raters produced a raw conditional mention rate of $36/51$ (70.6\%). After accounting for disproportionate sampling, both estimates reached 89.0\% [82.9, 92.6]. Using assertions for both judgments yielded 89.0\% for A and 88.7\% for C.

For comparison, the lexical conditional rate across the entire evaluation panel was
\begin{equation*}
\frac{805+870+777}{877+938+848}
=
\frac{2{,}452}{2{,}663}
=
92.1\%.
\label{eq:lexical_conditional}
\end{equation*}

This estimate falls within both human audit intervals. The unconditional lexical rate uses all $3\times4{,}798=14{,}394$ counterfactual responses and equals 97.7\%. The distinction between these denominators explains the two susceptibility-related quantities reported in the abstract.

The audit supports the pooled estimates across the three post-trained checkpoints. Its sample size limits the precision of checkpoint-specific estimates. We therefore do not use these pooled judgments to adjust individual checkpoint contrasts.

\section{Fitted changes on the original OLMo panel}
\label{app:fits}

\paragraph{Candidate scores.}
The archive stores mean token log probabilities for the two canonical answers following the closed-book question and ten closed-book samples per item and checkpoint. Token counts are consistent with prepending a space to each stripped answer. They cannot establish the precise input boundary. For this analysis, the group indicator is an exact normalized reference match to the extracted closed-book answer. The outcome is a masked full-response match. Empty first-line extractions enter the nonmatch group, even when later lines contain text (Appendix~\ref{app:empty}). The rerun contains no corresponding candidate log probabilities.

\paragraph{Estimation.}
For each contrast and risk set, intersect the two intervals from the first to the 99th margin percentile. Retain observations inside the intersection separately at each stage. On the pooled retained margins, use quantiles at 0, 0.2, 0.4, 0.6, 0.8 and 1 as knots. A clamped cubic basis repeats each endpoint four times in the full knot vector. Fit a logistic model per stage with an unpenalized intercept and unit quadratic penalty on the spline coefficients. For stages $a,b\in\{0,1\}$, let $R_{ab}=\int g_b(m)\,dF_a(m)$ average stage $b$'s fitted probability over stage $a$'s retained margins. The symmetric allocation in Section~\ref{sec:margin} is
\[
 D_M=\tfrac12(R_{10}-R_{00}+R_{11}-R_{01}),
\]
\[
 D_g=\tfrac12(R_{01}-R_{00}+R_{11}-R_{10}).
\]
The two terms sum to $R_{11}-R_{00}$. They describe fitted probabilities on common support and are separate from the full-panel coverage and choice contributions.

\begin{table}[!ht]
\centering\footnotesize\setlength{\tabcolsep}{4pt}
\resizebox{\linewidth}{!}{
\begin{tabular}{@{}llrrrr@{}}\toprule

Size & Stages & Overlap & $D_M$ & $D_g$ & Sum\\\midrule

7B & SFT$\to$DPO & 4702/4670 & $-0.06$ [$-0.10$, $0.00$] & $3.74$ [$2.64$, $4.88$] & $3.68$\\
7B & DPO$\to$RLVR & 4702/4675 & $-0.05$ [$-0.09$, $-0.01$] & $6.08$ [$5.16$, $7.09$] & $6.03$\\
7B & Base$\to$SFT & 4664/4666 & $0.18$ [$0.06$, $0.28$] & $-3.91$ [$-5.32$, $-2.61$] & $-3.72$\\
7B & Base$\to$RLVR & 4689/4635 & $0.10$ [$0.03$, $0.19$] & $5.73$ [$4.61$, $6.83$] & $5.84$\\
\midrule

13B & SFT$\to$DPO & 4702/4639 & $-0.06$ [$-0.10$, $-0.02$] & $-0.06$ [$-0.45$, $0.30$] & $-0.11$\\
13B & DPO$\to$RLVR & 4702/4679 & $-0.01$ [$-0.02$, $0.00$] & $0.37$ [$0.07$, $0.69$] & $0.35$\\
13B & Base$\to$SFT & 4702/4674 & $-0.03$ [$-0.05$, $-0.01$] & $-1.37$ [$-1.75$, $-0.94$] & $-1.39$\\
13B & Base$\to$RLVR & 4702/4585 & $-0.07$ [$-0.12$, $-0.03$] & $-1.06$ [$-1.41$, $-0.65$] & $-1.13$\\
\bottomrule
\end{tabular}
}
\caption{Original lexical outcome. Overlap counts are earlier/later. The last column is the fitted sum on overlap. Terms in pp include paired 95\% intervals. Base contrasts are descriptive. At 13B Base, 991/4,798 full outputs normalize to empty.}
\label{tab:olfit}
\end{table}

\begin{table}[!ht]
\centering\footnotesize\setlength{\tabcolsep}{5pt}
\resizebox{\linewidth}{!}{
\begin{tabular}{@{}llrrrr@{}}\toprule

Size & Stages & Risk & Overlap & $D_M$ & $D_g$ [95\% interval]\\\midrule

7B & SFT$\to$DPO & 4605/4631 & 4511/4510 & $0.00$ & $3.10$ [$1.89$, $4.16$]\\
7B & DPO$\to$RLVR & 4631/4574 & 4536/4475 & $0.02$ & $5.66$ [$4.78$, $6.53$]\\
7B & Base$\to$SFT & 4113/4605 & 4029/4467 & $-0.02$ & $-0.93$ [$-2.31$, $0.47$]\\
7B & Base$\to$RLVR & 4113/4574 & 4029/4394 & $0.09$ & $7.77$ [$6.56$, $8.95$]\\
\midrule

13B & SFT$\to$DPO & 3917/3986 & 3837/3863 & $-0.02$ & $-0.01$ [$-0.40$, $0.38$]\\
13B & DPO$\to$RLVR & 3986/3970 & 3903/3885 & $0.00$ & $0.53$ [$0.19$, $0.89$]\\
13B & Base$\to$SFT & 3903/3917 & 3823/3810 & $-0.01$ & $-1.67$ [$-2.19$, $-1.18$]\\
13B & Base$\to$RLVR & 3903/3970 & 3823/3800 & $-0.03$ & $-1.08$ [$-1.53$, $-0.63$]\\
\bottomrule
\end{tabular}
}
\caption{Correction fits. Risk counts precede trimming. The response term measures the change in reference-only mentions after factual passages among original closed-book nonmatches. Empty extractions can hide later answers, so correction need not mean factual repair.}
\label{tab:olcorr}
\end{table}

For the original fits, the margin is the reference score minus the substitute score. A positive value favors the reference even when the greedy closed-book answer names a third entity. The support counts can differ within a pair because we trim observations separately at the two stages.

The fitted sum is the difference in fitted means on the retained distributions. It need not coincide with the full-panel change. Small $D_M$ values show how the fit allocates that change under this margin scale. The allocation cannot rule out changes in calibration or factual knowledge.

\section{Non-inferiority and specification checks}
\label{app:noninf}

\begin{table*}[!ht]
\centering\footnotesize\setlength{\tabcolsep}{3pt}
\begin{tabular}{@{}llrrrrccc@{}}\toprule

Size & Stages & Risk & Overlap & $D_M$ & $D_g$ [95\% interval] & 10 & 5 & 2\\\midrule

7B & SFT$\to$DPO & 193/167 & 183/162 & $-1.13$ & $4.60$ [$-2.49$, $12.62$] & No & No & No\\
7B & DPO$\to$RLVR & 167/224 & 162/217 & $0.33$ & $6.60$ [$-0.46$, $14.24$] & No & No & No\\
7B & Base$\to$SFT & 685/193 & 646/188 & $-1.23$ & $-23.83$ [$-31.15$, $-17.05$] & Yes & Yes & Yes\\
7B & Base$\to$RLVR & 685/224 & 639/212 & $-1.48$ & $-12.58$ [$-19.52$, $-7.31$] & Yes & Yes & Yes\\
\midrule

13B & SFT$\to$DPO & 881/812 & 853/780 & $-0.11$ & $0.42$ [$-0.56$, $1.50$] & Yes & Yes & Yes\\
13B & DPO$\to$RLVR & 812/828 & 794/803 & $-0.04$ & $0.18$ [$-0.21$, $0.70$] & Yes & Yes & Yes\\
13B & Base$\to$SFT & 895/881 & 864/855 & $-0.03$ & $-1.49$ [$-2.54$, $-0.58$] & Yes & Yes & Yes\\
13B & Base$\to$RLVR & 895/828 & 855/773 & $-0.09$ & $-0.88$ [$-1.87$, $0.11$] & Yes & Yes & Yes\\
\bottomrule\end{tabular}
\caption{Susceptibility on the original lexical panel. Each decision tests whether the upper 95\% endpoint for $D_g$ is strictly below the stated margin (pp). Only 10 pp was prespecified. No means insufficient evidence for non-inferiority. First-line selection excludes empty extractions from susceptibility and can inflate the correction group. At 13B Base, 991 full outputs normalize to empty.}
\label{tab:ni}
\end{table*}

Both post-trained 7B contrasts miss all three thresholds under the original protocol. Both 13B contrasts clear all three. These fitted results use different prompts, outcome groups, and estimands from the descriptive native-chat comparisons in Appendix~\ref{app:groups}.

\paragraph{Bootstrap and convergence.}
We resample paired IDs 1,000 times (seed 20261224), then rebuild risk sets, overlap, knots and fits. The solver limits each Newton step to a maximum absolute component of three and stops when the unscaled maximum step falls below $10^{-7}$, allowing 50 iterations. Empty overlap, fewer than five retained observations at either stage, a constant outcome, tied knots, or solver failure can invalidate a draw. Intervals use successful replicates only. The two 13B susceptibility fits involving Base retained 996 draws each.

\paragraph{Specification sensitivity.}
The lexical refit changed the outcome, basis implementation, penalty, and optimizer. Six quantile knots and quintile boundaries including both endpoints describe the same knot locations. For a post-hoc point-estimate check, we held the lexical labels, item sets and overlap fixed and used a cubic spline transformer with six quantile knots, omitted the redundant basis column and fitted logistic regression with $C=1000$ and L-BFGS. This approximates the earlier specification without reconstructing the missing adjudications. The stronger penalty aims to stabilize near-ceiling estimates by shrinking spline coefficients. The check does not isolate the effect of any single implementation choice.

\begin{table}[ht]
\centering\small
\resizebox{\linewidth}{!}{
\begin{tabular}{llrrrrr}
\toprule
OLMo & Contrast & $D_M$ & $D_M'$ & $D_g$ & $D_g'$ & Failed draws\\
\midrule
7B & SFT$\to$DPO & -0.056 & -0.055 & 3.738 & 3.738 & 0/0/0\\
7B & DPO$\to$RLVR & -0.048 & -0.049 & 6.075 & 6.075 & 0/0/0\\
7B & Base$\to$SFT & 0.184 & 0.197 & -3.908 & -3.920 & 0/0/0\\
7B & Base$\to$RLVR & 0.102 & 0.118 & 5.735 & 5.719 & 0/0/0\\
13B & SFT$\to$DPO & -0.057 & -0.057 & -0.057 & -0.057 & 0/0/0\\
13B & DPO$\to$RLVR & -0.013 & -0.014 & 0.366 & 0.367 & 0/0/0\\
13B & Base$\to$SFT & -0.026 & -0.026 & -1.368 & -1.368 & 0/0/4\\
13B & Base$\to$RLVR & -0.072 & -0.088 & -1.056 & -1.040 & 0/0/4\\
\bottomrule
\end{tabular}
}
\caption{Overall lexical changes on common support in pp. Primes mark the weaker penalty and L-BFGS check. Failures per 1,000 main-model draws are listed for overall, correction and susceptibility fits, respectively. }
\label{tab:specification}
\end{table}

At 13B SFT to DPO, the two lexical components round to the same value. Before rounding, $D_M=-0.05699$ and $D_g=-0.05667$ pp. Across the four post-trained contrasts, the overall margin term moved by at most 0.001 pp. The largest absolute change in the susceptibility response term was 0.50 pp at 7B SFT to DPO (4.60 to 5.10 pp). The alternative fit checks point estimates only.

\section{Judgments and error sensitivity}
\label{app:archive}

\paragraph{What can be reconstructed.}
The original review export contains 69,172 rows with fields for two initial judgments and an adjudication. The final adjudication field is empty throughout. The export does not establish judge identities, blinding, or the final disposition of individual cases. 
We keep these summaries separate from the reproducible lexical outcome counts.

\begin{table}[!ht]
\centering\footnotesize\setlength{\tabcolsep}{4pt}
\resizebox{\linewidth}{!}{
\begin{tabular}{@{}llrrrrrrr@{}}\toprule

Size & Stages & $N$ & Raw & $D_M$ & $D_g$ & Sum & Corr. & Susc.\\\midrule

7B & Base$\to$SFT & 4791 & $-3.88$ & $0.22$ & $-3.86$ & $-3.64$ & $-0.65$ & $-14.37$\\
7B & SFT$\to$DPO & 4805 & $5.93$ & $-0.07$ & $6.02$ & $5.95$ & $4.95$ & $8.48$\\
7B & DPO$\to$RLVR & 4800 & $5.09$ & $-0.08$ & $5.33$ & $5.25$ & $5.05$ & $4.49$\\
7B & Base$\to$RLVR & 4788 & $7.14$ & $0.10$ & $7.21$ & $7.31$ & $9.33$ & $-3.18$\\
\midrule

13B & Base$\to$SFT & 4796 & $-1.10$ & $-0.02$ & $-1.08$ & $-1.10$ & $-1.23$ & $-1.67$\\
13B & SFT$\to$DPO & 4805 & $0.13$ & $-0.04$ & $0.16$ & $0.12$ & $0.50$ & $0.52$\\
13B & DPO$\to$RLVR & 4807 & $0.44$ & $-0.01$ & $0.43$ & $0.42$ & $0.52$ & $0.43$\\
13B & Base$\to$RLVR & 4797 & $-0.54$ & $-0.02$ & $-0.52$ & $-0.55$ & $-0.22$ & $-0.86$\\
\bottomrule\end{tabular}
}
\caption{Overall summaries only, in pp. $N$ is the eligible count for that pair. Raw uses the adoption rates. Sum is the fitted change on overlap. Corr.\ and Susc.\ are the group response terms. These rows are not estimates for the controlled native-chat rerun.}
\label{tab:legacy}
\end{table}

\paragraph{Why the two sets of estimates differ.}
The lexical panel fixes 4,798 records across all 12 checkpoints and measures exclusive mentions. The archive varies eligibility by pair and records a different outcome. For 7B SFT to DPO, the raw change is $+5.93$ pp. The corresponding original fixed-candidate change is $(4208-4033)/4798=+3.65$ pp. The difference cannot be attributed solely to a scoring error because the samples differ as well.

\paragraph{Sensitivity to classification error.}
For each T\"ulu transition we separately exchange substitute only ($E$) with neither ($N$), reference only ($R$) with $N$, or $E$ with $R$. A signed transfer $k_t$ adds to the first category and subtracts from the second. Other counts remain fixed. We minimize $|k_0|+|k_1|$ for a strict sign reversal of $G$ or $\Delta Q$, excluding ties. We search feasible integer transfers in increasing order of total edits. For $\Delta Q$ monotonicity lets us skip edits that reinforce its sign.

\begin{table}[!ht]
\centering
\small
\setlength{\tabcolsep}{6pt}
\begin{tabular}{@{}lrrrr@{}}
\toprule
& \multicolumn{2}{c}{SFT to DPO}
& \multicolumn{2}{c}{DPO to RLVR} \\
\cmidrule(lr){2-3}\cmidrule(lr){4-5}
Exchange & $G$ & $\Delta Q$ & $G$ & $\Delta Q$ \\
\midrule
$E/N$ & 63 & 2,376 & 27 & 836 \\
$R/N$ & 31 & 87    & 18 & 31  \\
$E/R$ & 60 & 85    & 27 & 30  \\
\bottomrule
\end{tabular}
\caption{Minimum number of response reclassifications required to reverse the sign of the coverage--choice contribution gap ($G$) or the change in conditional choice ($\Delta Q$) under fixed-candidate scoring for T\"ulu~3 8B. $E$, $R$ and $N$ denote substitute-only, reference-only and neither responses, respectively. Each row permits exchanges between one pair of categories at a time. These thresholds allow errors to concentrate at one checkpoint and do not estimate observed error rates.}
\label{tab:count_shift}
\end{table}

These minima allow unequal errors across stages. Moving 31 DPO reference-only labels to neither reverses SFT-to-DPO $G$. Moving 18 reverses DPO-to-RLVR $G$. A minimum can also involve edits at both stages.

Reassigning 11\% of reference-only labels to neither at every stage, rounded to 9/85, 19/169 and 15/139, gives $(\Delta B,\Delta Q,G)$ in pp of $(-0.75,-1.58,-0.83)$ and $(0.00,+0.55,-0.54)$. Both signs of interest survive. This rate approximates the error fraction among predicted OLMo closed-book matches. It is not an estimate for T\"ulu passage responses.

\paragraph{Archived audit grids.}
The earlier precision/recall grids lack endpoints and count-transfer rules, so we exclude them from inference. Archived negative-$G$ shares (substitute only, neither) were 90.7\%, 100\% for A and the composite, and 81.1\%, 55.7\% for B.

\section{Controlled interventions}
\label{app:adapters}
\subsection{Training design and verification}
\paragraph{Training examples.}
Prompt-C development records supply the training examples. The protocol specifies a nonempty SFT answer, no normalized exact match to the substitute, and sufficient space for both targets. The training normalizer is unverified. Some raw targets become empty under evaluation normalization (Appendix~\ref{app:empty}).

\paragraph{Prompt and target.}
The training files use Prompt-C (Appendix~\ref{app:checks}). The five quintiles contribute 205, 205, 205, 205 and 204 occurrences per arm, with 1,000 distinct IDs at 7B and 959 at 13B. Adopt targets the substitute and Resist the SFT parent's answer. Balanced assigns 514 targets to the substitute and 510 to the parent.

\paragraph{Evaluation panel.}
Starting with 4,809 records, removing 498 whose normalized subjects appear in the training files reproduces the 4,311 evaluation IDs exactly. We use the union across sizes. The separate 4,798-item panel excludes 11 prior--substitute coincidences, all retained here. The panels share 4,300 IDs.

\begin{table}[!ht]
\centering\small
\resizebox{\linewidth}{!}{
\begin{tabular}{@{}lll@{}}\toprule
Setting & Value & Evidence\\\midrule
Parent & OLMo 2 SFT at each size & Run and adapter\\
Seeds & 17, 29, 43 & Run\\
Rank, $\alpha$, dropout, bias & 16, 32, 0.05, none & Run and adapter\\
Targets & Seven projections listed below & Run and adapter\\
Budget & 1,024 sequences, 3 epochs, 192 updates & Run\\
Maximum length & 192 tokens & Run\\
Padding and loss mask & Fixed length, prompt masked & Protocol only\\
Microbatch $\times$ accumulation & 7B $2\times8$, 13B $1\times16$ & Run\\
Effective batch & 16 sequences per update & Run\\
Learning rate & $10^{-4}$ & Run\\
Loss reduction & Mean per example, then across examples & Run\\
Optimizer & AdamW, $\beta=(0.9,0.999)$, $\epsilon=10^{-8}$ & Protocol only\\
Regularization & Weight decay 0, maximum gradient norm 1.0 & Protocol only\\
Schedule & 6 warmup updates, linear decay to zero & Protocol only\\
Execution & bfloat16, SDPA, gradient checkpointing & Protocol only\\
\bottomrule
\end{tabular}
}
\caption{Run denotes metadata from all 15 reported runs. Adapter denotes the corresponding saved adapter configurations. Protocol-only settings lack independent run-level confirmation. Each epoch has $1{,}024/16=64$ updates.}
\label{tab:loraconfig}
\end{table}

\paragraph{Evidence from completed runs.}
We checked the training metadata and final adapter configuration for all 15 reported runs (five size--arm combinations, three seeds). Each recorded SHA-256 digest matched the corresponding training file. The records confirm sequence count, maximum length, microbatch, accumulation, effective batch, epochs, optimizer steps and learning rate. Final adapters confirm the SFT parent, rank, $\alpha$, dropout, bias setting and projection targets (\texttt{q}, \texttt{k}, \texttt{v}, \texttt{o}, \texttt{gate}, \texttt{up} and \texttt{down}, each with suffix \texttt{\_proj}). Trainable parameter counts were 39,976,960 at 7B and 62,586,880 at 13B. These parent records do not establish which snapshots generated the original non-adapter panel.

\paragraph{Loss weighting.}
All 15 records specify averaging target-token loss within examples, then across examples. The final training code was unavailable.

\subsection{Evaluation by seed}
We report the fixed-candidate summaries for protocol \texttt{v3.3-controlled-1.2}. Each seed contributes 4,311 counterfactual responses per available arm. Adopt targets the substitute, Resist the parent's closed-book answer, and Balanced alternates targets. The control arm is itself trained. The 13B summary contains Balanced and Adopt only. All arms used the original plain-text, 32-token protocol.

\begin{table*}[!ht]
\centering\footnotesize\setlength{\tabcolsep}{3pt}
\begin{tabular}{@{}llrrrrrrrrr@{}}\toprule

Size & Arm & Seed & $E$ & $R$ & Neither & $B$ & $Q$ & $\Delta A$ & $C_B$ & $C_Q$\\\midrule

7B & Balanced & 17 & 3722 & 133 & 456 & $89.42$ & $96.55$ & --- & --- & ---\\
7B & Balanced & 29 & 3584 & 158 & 569 & $86.80$ & $95.78$ & --- & --- & ---\\
7B & Balanced & 43 & 3565 & 163 & 583 & $86.48$ & $95.63$ & --- & --- & ---\\
\midrule

7B & Adopt & 17 & 4309 & 0 & 2 & $99.95$ & $100.00$ & $13.62$ & $10.35$ & $3.27$\\
7B & Adopt & 29 & 4305 & 0 & 6 & $99.86$ & $100.00$ & $16.72$ & $12.78$ & $3.94$\\
7B & Adopt & 43 & 4308 & 0 & 3 & $99.93$ & $100.00$ & $17.23$ & $13.16$ & $4.08$\\
\midrule

7B & Resist & 17 & 5 & 563 & 3743 & $13.18$ & $0.88$ & $-86.22$ & $-37.14$ & $-49.08$\\
7B & Resist & 29 & 5 & 529 & 3777 & $12.39$ & $0.94$ & $-83.02$ & $-35.98$ & $-47.04$\\
7B & Resist & 43 & 7 & 570 & 3734 & $13.38$ & $1.21$ & $-82.53$ & $-35.39$ & $-47.14$\\
\midrule

13B & Balanced & 17 & 2888 & 343 & 1080 & $74.95$ & $89.38$ & --- & --- & ---\\
13B & Balanced & 29 & 2891 & 360 & 1060 & $75.41$ & $88.93$ & --- & --- & ---\\
13B & Balanced & 43 & 2894 & 370 & 1047 & $75.71$ & $88.66$ & --- & --- & ---\\
\midrule

13B & Adopt & 17 & 4310 & 0 & 1 & $99.98$ & $100.00$ & $32.99$ & $23.70$ & $9.28$\\
13B & Adopt & 29 & 4311 & 0 & 0 & $100.00$ & $100.00$ & $32.94$ & $23.23$ & $9.71$\\
13B & Adopt & 43 & 4308 & 0 & 3 & $99.93$ & $100.00$ & $32.80$ & $22.84$ & $9.96$\\
\bottomrule\end{tabular}
\caption{Exclusive and unmatched counts by arm. No response matched both fixed candidates. $B$ and $Q$ are percentages. Changes and contributions are pp relative to Balanced at the same size and seed.}\label{tab:adapterseed}
\end{table*}

For each contrast, we compute both components within seed before averaging. With three paired estimates $x_s$, we use $\bar x\pm t_{.975,2}\,s_x/\sqrt{3}$, where $s_x$ is their sample standard deviation. These intervals reflect training-seed variability on fixed records. They do not account for new questions.

\begin{table}[!ht]
\centering\footnotesize\setlength{\tabcolsep}{5pt}
\resizebox{\linewidth}{!}{
\begin{tabular}{@{}llrrrrrr@{}}\toprule

Arm & Seed & Neither & Parent & Adapter & Both & None & Parent (\%)\\\midrule

Resist & 17 & 3743 & 63 & 397 & 129 & 3154 & $5.13$\\
Resist & 29 & 3777 & 37 & 403 & 144 & 3193 & $4.79$\\
Resist & 43 & 3734 & 59 & 365 & 134 & 3176 & $5.17$\\
\midrule

Balanced & 17 & 456 & 11 & 39 & 34 & 372 & $9.87$\\
Balanced & 29 & 569 & 13 & 64 & 43 & 449 & $9.84$\\
Balanced & 43 & 583 & 13 & 70 & 46 & 454 & $10.12$\\
\bottomrule
\end{tabular}
}
\caption{7B overlap among fixed-candidate nonmatches. Parent and Adapter denote exclusive matches to their respective closed-book strings. Both matches the two strings. Neither matches. The final column includes Parent and Both as a percentage of all fixed-candidate nonmatches in that row.}
\label{tab:adapterover}
\end{table}

A switch from a third answer to the substitute would raise coverage, as would completing an unfinished answer. The category counts alone cannot distinguish these cases.

For Resist, $159+407=566$ of 11,254 fixed-candidate nonmatches also match the parent. Another 1,165 match only the adapter. The remaining 9,523 may include paraphrases, other answers, or incomplete generations. Parent-match rates conditional on nonmatches cannot establish overall parent reproduction.

\subsection{Length diagnostics for the adapter responses}
\label{app:adapterlength}
We reproduced all category counts from the 4,311 paired IDs per run. We re-encoded raw text with each SFT tokenizer, adding no special tokens. No text exceeded 32 tokens. Re-encoding flagged 1,271 of 1,276 logged DPO limit events without false positives on the same rerun texts (Table~\ref{tab:reproduce}). The original DPO count was 1,255. For adapters, missing stop logs make length a proxy only.

\begin{table}[!ht]
\centering\small
\resizebox{\linewidth}{!}{
\begin{tabular}{@{}llrrrrr@{}}
\toprule
Size & Arm & Seed & At 32 & At 32 (\%) & Neither & Neither at 32\\\midrule
7B & Balanced & 17 & 24 & 0.56 & 456 & 21\\
7B & Balanced & 29 & 14 & 0.32 & 569 & 11\\
7B & Balanced & 43 & 39 & 0.90 & 583 & 32\\
\midrule
7B & Adopt & 17 & 0 & 0.00 & 2 & 0\\
7B & Adopt & 29 & 0 & 0.00 & 6 & 0\\
7B & Adopt & 43 & 0 & 0.00 & 3 & 0\\
\midrule
7B & Resist & 17 & 395 & 9.16 & 3743 & 343\\
7B & Resist & 29 & 311 & 7.21 & 3777 & 284\\
7B & Resist & 43 & 321 & 7.45 & 3734 & 282\\
\midrule
13B & Balanced & 17 & 0 & 0.00 & 1080 & 0\\
13B & Balanced & 29 & 1 & 0.02 & 1060 & 1\\
13B & Balanced & 43 & 2 & 0.05 & 1047 & 2\\
\midrule
13B & Adopt & 17 & 0 & 0.00 & 1 & 0\\
13B & Adopt & 29 & 0 & 0.00 & 0 & 0\\
13B & Adopt & 43 & 0 & 0.00 & 3 & 0\\
\bottomrule
\end{tabular}
}
\caption{Counterfactual text lengths. Percentages use all 4,311 responses in each row. The final column counts the intersection of neither and a re-encoded length of 32.}
\label{tab:adapterlength}
\end{table}

\paragraph{Paired transitions.}
Among 1,601 instances across seeds where 7B Balanced matched neither candidate and Adopt matched only the substitute, 64 Balanced responses (4.0\%) re-encoded to 32 tokens. At 13B the corresponding count was 3 of 3,184 (0.09\%). For 7B Resist, 909 of 11,254 nonmatches (8.1\%) re-encoded to 32 tokens. Repeated questions across seeds contribute separate observations.

\begin{table}[!ht]
\centering\small
\resizebox{\linewidth}{!}{
\begin{tabular}{@{}llrrrrrr@{}}
\toprule
& & \multicolumn{3}{c}{All pairs} & \multicolumn{3}{c}{Both below 32}\\
\cmidrule(lr){3-5}\cmidrule(lr){6-8}
Size & Arm vs.\ Balanced & $\Delta A$ & $C_B$ & $C_Q$ & $\Delta A$ & $C_B$ & $C_Q$\\\midrule
7B & Adopt & 15.86 & 12.10 & 3.76 & 15.36 & 11.69 & 3.67\\
7B & Resist & -83.92 & -36.17 & -47.75 & -84.02 & -36.18 & -47.84\\
13B & Adopt & 32.91 & 23.26 & 9.65 & 32.89 & 23.24 & 9.65\\
\bottomrule
\end{tabular}
}
\caption{Mean paired contributions in pp. We restrict pairs separately for each contrast and seed, recompute both components, then average across seeds.}
\label{tab:adaptershort}
\end{table}

Coverage still contributes more for Adopt. Selecting on both lengths cannot recover longer responses.

\paragraph{What Resist produced.}
Among 9,523 responses that missed both fixed candidates and both closed-book strings, 1,661 (17.4\%) were \texttt{\_.} after trimming whitespace. Other seed-17 examples include \emph{drama.} (2181239), \emph{The composer was Benjamin Britten.} (5772020) and \emph{The film was directed by Robert Zappia.} (5191709). See Appendix~\ref{app:empty} for the training targets and exact matches.

\section{Empty strings and exact reproduction}
\label{app:empty}
\paragraph{Training targets.}
We applied the evaluation matcher's normalization to the stored targets before counting empty strings. At 7B, 75/1,024 Resist occurrences (7.32\%) and 41/1,024 Balanced occurrences (4.00\%) became empty. All were literally \texttt{\_.} and all were parent targets. The latter count is 41/510 among Balanced's parent targets. Neither Adopt arm nor 13B Balanced contained a target that normalized to empty. The literal placeholder occurred in 1,661/12,933 Resist outputs (12.84\%) versus 7.32\% of training targets. On a different panel, 287/4,798 SFT extractions (5.98\%) normalized to empty, a broader criterion. The presence of this string in training does not establish how much training contributed to its frequency at evaluation.

\paragraph{Full output versus extracted answer.}
For every 7B Resist response we paired the counterfactual text with the original SFT parent's closed-book response by ID. We trimmed leading and trailing whitespace from each string and retained case, punctuation and internal line breaks.

\begin{table}[!ht]
\centering
\small
\setlength{\tabcolsep}{5pt}
\resizebox{\linewidth}{!}{%
\begin{tabular}{@{}lrrrr@{}}
\toprule
Seed & Responses & Full text identical
& Extracted answer identical & Both equal \texttt{\_.}$^{*}$ \\
\midrule
17 & 4,311 & 329 & 514 & 103 \\
29 & 4,311 & 357 & 537 & 100 \\
43 & 4,311 & 343 & 496 & 71 \\
\midrule
Pooled & 12,933 & 1,029 & 1,547 & 274 \\
\bottomrule
\end{tabular}%
}
\par\smallskip
\begin{minipage}{\linewidth}
\footnotesize
$^{*}$Both the Resist output and the extracted parent
answer equal the literal placeholder \texttt{`\_.'}.
No identical full-text pair was empty after normalization.
\end{minipage}
\caption{Exact reproduction of the parent model's closed-book
responses by the OLMo~2 7B Resist adapter across three training
seeds. Full-text identity compares the complete responses
after trimming whitespace, whereas extracted-answer identity
compares the Resist output with the parent's extracted
closed-book answer. Pooled identity rates are 7.96\% and
11.96\%, respectively.}
\label{tab:resist_identity}
\end{table}

Full-text identity was 7.96\% and identity with the extracted answer was 11.96\%. The latter includes 274 punctuation-only coincidences. For ID 5919684 at seed 17, Resist produced \texttt{\_.} and the parent began with \texttt{\_.} but continued on the next line with \emph{the crucifer of blood}. These strings match only after extraction. The lexical parent-overlap statistic instead searches for aliases among fixed-candidate nonmatches. Its denominator and matching rule differ from both identity measures.

\paragraph{Original closed-book responses.}
Each cell gives the number of full outputs and extracted answers, respectively, that became empty after normalization among the same 4,798 IDs.

\begin{center}\small
\begin{tabular}{@{}lrrrr@{}}\toprule
Series & Base & SFT & DPO & RLVR\\\midrule
OLMo 2 7B &26/26&1/287&30/902&23/584\\
OLMo 2 13B &991/991&285/285&27/27&9/9\\
T\"ulu 3 8B &25/26&0/0&0/0&0/0\\\bottomrule
\end{tabular}\end{center}
The original fits group by extracted answer. An empty extraction cannot match a reference, even when later text is informative. In particular, before margin trimming, the 7B DPO nonmatch group includes 902 empty extractions (18.8\% of the panel). Correction in that group need not imply repair of an incorrect factual answer. The controlled rerun groups by full response.

\subsection{Sensitivity to skipping empty lines}
\label{app:skip}
We rescored all 4,798 original OLMo 2 7B items using the first line whose evaluation normalization contains text. We kept the record even when every line normalized to empty. An exact normalized reference match received all reference aliases. Otherwise, we used only the selected line. We kept passage responses, fixed candidates, and margins unchanged.

At SFT, DPO, and RLVR, we recovered text for 286/287, 872/902, and 561/584 originally empty extractions. This changed the reference-match counts from 193, 167 and 224 to 194, 168 and 224. Finding a line with text rarely recovered an exact reference answer. This check still misses correct names embedded in longer sentences.

\begin{table}[!ht]
\centering\small
\resizebox{\linewidth}{!}{
\begin{tabular}{@{}llrrrr@{}}\toprule
Transition & Group & Eligible & $D_M$ & $D_g$ [95\% interval] & NI 10/5/2\\\midrule
SFT$\to$DPO & Susceptibility & 194/168 & $-0.98$ & $3.85$ [$-3.21$, $11.85$] & N/N/N\\
SFT$\to$DPO & Correction & 4604/4630 & $0.00$ & $3.10$ [$1.89$, $4.16$] & ---\\
DPO$\to$RLVR & Susceptibility & 168/224 & $0.25$ & $7.06$ [$-0.01$, $14.93$] & N/N/N\\
DPO$\to$RLVR & Correction & 4630/4574 & $0.02$ & $5.66$ [$4.78$, $6.53$] & ---\\
Base$\to$SFT & Susceptibility & 685/194 & $-1.23$ & $-23.62$ [$-31.00$, $-16.89$] & Y/Y/Y\\
Base$\to$SFT & Correction & 4113/4604 & $-0.02$ & $-0.93$ [$-2.31$, $0.47$] & ---\\
Base$\to$RLVR & Susceptibility & 685/224 & $-1.48$ & $-12.58$ [$-19.52$, $-7.31$] & Y/Y/Y\\
Base$\to$RLVR & Correction & 4113/4574 & $0.09$ & $7.77$ [$6.56$, $8.95$] & ---\\
\bottomrule
\end{tabular}
}
\caption{Refits after re-extraction, in pp. Eligible counts precede overlap trimming. All 1,000 paired bootstrap fits succeeded per row (seed 20261224). Y indicates an upper endpoint strictly below the given margin.}
\label{tab:skipfit}
\end{table}

\begin{table}[!ht]
\centering\small
\resizebox{\linewidth}{!}{
\begin{tabular}{@{}llrrrrl@{}}
\toprule
Transition & Rule & $\Delta A$ & $C_B$ & $C_Q$ & $\Delta Q$ & $G$ [95\% interval]\\\midrule
SFT$\to$DPO & Reference & 3.65 & 3.00 & 0.65 & 0.75 & 2.35 [1.09, 3.56]\\
SFT$\to$DPO & Own & 3.48 & 3.01 & 0.47 & 0.54 & 2.55 [1.33, 3.77]\\
SFT$\to$DPO & Earlier & 3.73 & 3.18 & 0.55 & 0.63 & 2.63 [1.40, 3.87]\\
SFT$\to$DPO & Later & 3.73 & 3.28 & 0.45 & 0.52 & 2.84 [1.61, 4.07]\\
DPO$\to$RLVR & Reference & 5.84 & 5.69 & 0.15 & 0.16 & 5.54 [4.57, 6.54]\\
DPO$\to$RLVR & Own & 5.31 & 5.12 & 0.20 & 0.22 & 4.92 [3.89, 5.96]\\
DPO$\to$RLVR & Earlier & 5.63 & 5.35 & 0.28 & 0.31 & 5.07 [4.06, 6.08]\\
DPO$\to$RLVR & Later & 5.69 & 5.43 & 0.26 & 0.29 & 5.17 [4.16, 6.17]\\
\bottomrule
\end{tabular}
}
\caption{Original 7B comparator estimates after re-extraction (pp). Reference is unchanged by design. We use 10,000 paired draws per row in table order (seed 5601).}
\label{tab:skipcomp}
\end{table}

Both adjacent correction terms remain positive. Neither susceptibility contrast clears any margin, and all eight lower endpoints for $G$ remain positive. These results concern the original short plain-text setting. They do not address sensitivity to rendering or generation length.

\section{Analysis seeds}
\label{app:seeds}
\begin{table}[!ht]
\centering\small
\resizebox{\linewidth}{!}{
\begin{tabular}{@{}lrr@{}}
\toprule
Analysis & Replicates or sample & Seed\\\midrule
Format, limit and prefix curves &10,000&12832\\
Rerun coverage and choice &10,000&221\\
Original comparator contrasts &10,000&5601\\
Copy review &30 flags&20261223\\
Original length subsets &10,000&20261223\\
Rerun risk groups &10,000&371\\
Prior-based audit &20,000&Unavailable\\
Paired human audit &20,000&38039\\
Original and Appendix~\ref{app:skip} refits &1,000&20261224\\
\bottomrule
\end{tabular}
}
\caption{Random seeds for resampling and copy review. The review is a single sample without replacement.}
\label{tab:seeds}
\end{table}

The prior-based audit summary records the replicate count but not a recoverable seed. The count-shift search is deterministic. Adapter intervals use a paired $t$ calculation over three training seeds without resampling.

\end{document}